%% file: main.tex
\documentclass{article}

\usepackage{arxiv}

\usepackage[utf8]{inputenc} 
\usepackage[T1]{fontenc}    

\usepackage{hyperref}       
\usepackage{url}            
\usepackage{booktabs}       
\usepackage{amsfonts}       
\usepackage{nicefrac}       
\usepackage{microtype}      
\usepackage{lipsum}		

\usepackage{amssymb}
\usepackage{todonotes}
\usepackage{float}
\usepackage{tabularx}
\usepackage{booktabs}
\usepackage{multirow}
\usepackage{makecell}
\usepackage{utfsym} 
\usepackage{url}
\usepackage{amsmath}

\usepackage{threeparttable}
\usepackage{algorithm2e}
\usepackage{adjustbox}
\usepackage{caption,subcaption}   

\usepackage{tikz}

\usepackage[numbers]{natbib}
\usepackage{doi}
\input{macros.tex}
\newcommand{\cmark}{\usym{1F5F8}}

\newcommand{\toolkitname}{Track-It\xspace}
\newcommand{\toolkitnameshort}{Track-It\xspace}

\title{\toolkitname: An Open-Source Toolkit for Synchronized Multimodal Data Collection, Annotation, and Face Anonymization}

\author{
    Beatriz V. P. Moura\textsuperscript{1,2}, 
    Marcos M. Nunes\textsuperscript{1,2}, 
    Gustavo P. C. P. da Luz\textsuperscript{1,2}, 
    Miguel B. Simoes\textsuperscript{1,2}, \\
    Victor Wu\textsuperscript{1,2}, 
    Nicolas H. Silva\textsuperscript{1,2}, 
    Jaime A. D. Vargas\textsuperscript{1,2}, 
    Amparo D. Munoz\textsuperscript{1,3}, 
    Saulo A. Moraes\textsuperscript{1,3}, \\
    Felipe A. de Paula Santos\textsuperscript{1,3}, 
    Fabio Grassiotto\textsuperscript{1,3}, 
    Anderson Rocha\textsuperscript{1,2}, 
    Levy Boccato\textsuperscript{1,2}, 
    Edson Borin\textsuperscript{1,2,*} \\[6pt]
    \normalfont\normalsize
    \textsuperscript{1}Hub for Artificial Intelligence and Cognitive Architectures (H.IAAC), Campinas, Brazil \\
    \textsuperscript{2} University of Campinas, Campinas, Brazil \\
    \textsuperscript{3}Instituto de Pesquisas Eldorado, Campinas, Brazil \\[3pt]
    \normalfont\footnotesize
    \textsuperscript{*}Corresponding author: \texttt{borin@unicamp.br}
}

\date{}

\renewcommand{\shorttitle}{\toolkitname: Synchronized Multimodal Collection, Annotation, and Anonymization}

\hypersetup{
pdftitle={\toolkitname: An Open-Source Toolkit for Synchronized Multimodal Data Collection, Annotation, and Anonymization},
pdfsubject={q-bio.NC, q-bio.QM},
pdfauthor={Beatriz V.P. Moura, Marcos M. Nunes, Gustavo P. C. P. da Luz, Miguel B. Simoes, Victor Wu, Nicolas H. Silva, Jaime A. D. Vargas, Amparo D. Munoz, Saulo A. Moraes, Felipe A. de Paula Santos, Fabio Grassiotto, Anderson Rocha, Levy Boccato, Edson Borin},
pdfkeywords={Open source toolkit, Multimodal data collection, Sensor synchronization, Data annotation, Privacy preservation},
}

\begin{document}
\maketitle
\begin{abstract}
    This work presents \toolkitname, an open source toolkit for building high-quality multimodal datasets for Human Activity Recognition (HAR). 
    Unlike prior work, which mostly releases only the collected dataset or a lightweight pre-processing script, the proposed toolkit integrates, in a single pipeline, a smartphone-based data acquisition application, a server-side backend for data synchronization, validation and processing, a face-masking anonymization application, a data labeling, and a visualization interface. 
    To synchronize recordings across devices, the server provides a common time reference, and the acquisition app estimates each device's clock offset from that reference and applies it to the recorded timestamps.
    The toolkit has been used in a collection validation session with six smartphones, five recording accelerometer, linear accelerometer, and gyroscope data and one dedicated to video, producing 45 sensor channels at sampling rates of 10 and 100\,Hz.
    Experiments with five synchronized smartphones show that inter-device lag, \ie, the offset with which the same movement appears in the recordings of different devices, remains below half a sampling period, with the largest absolute mean inter-device lag of 3.75\,ms and no relative drift between devices throughout the collection. 
    The face anonymization solution combines automatic computer-vision detection with human auditing, reaching 94.59\% masking coverage at the automatic stage and improving with manual auditing to full agreement, evaluated on 25
    annotated videos. 
    These results demonstrate temporal consistency, data quality, and scalability, with an annotation pipeline enabling precise activity labeling on 
    synchronized sensor signals and video.
\end{abstract}

\keywords{Open source Toolkit \and Multi modal Data Collection \and Sensor Synchronization \and Data Annotation \and Privacy Preservation.}

\section{Introduction}
\label{sec:introduction}

Human activity recognition (HAR) based on inertial sensors embedded in smartphones is an active research field, driven by applications ranging from health monitoring to logistics and human-computer interaction~\cite{Ronao2016Human,Cheng2013Nuactiv}. 
Much of this progress depends on the availability of high-quality multimodal datasets, collected with multiple devices and across multiple activity domains.  Although several HAR datasets provide well-described acquisition protocols, the level of documentation varies considerably across the literature. In many cases, released resources focus primarily on data access, reading, or pre-processing scripts ~\cite{anguita2013public,yan2021tndahar,choudhury2021harsense}, while details needed to fully reproduce the collection procedure such as device configuration, sensor placement, synchronization, activity execution, and annotation are reported with varying levels of completeness. In addition, some collection tools are limited by the number of devices operating simultaneously, which poses a challenge for building datasets aimed at models that work regardless of the sensor position on the body and that target domain generalization~\cite{stisen2015smart,Lu2022Semanticdiscriminative}.

Beyond the number of devices, heterogeneity
across Android smartphones introduces additional
challenges for data collection. Although Android
provides common sensor APIs, smartphones from
different manufacturers may differ in sensor
availability, supported sampling rates, and
sensor-driver behavior~\cite{stisen2015smart}.
These differences can complicate the reproduction
of collection protocols across devices and
motivate configurable acquisition and
per-device data quality monitoring.

For datasets released with multiple collection devices, temporal synchronization still needs to be addressed. 
The most common strategies in the literature stamp each sample with a reference clock, either local and network-adjusted~\cite{stisen2015smart} or distributed by a central device that coordinates the others~\cite{Gjoreski2018University}. 
Both approaches face difficulties when the sampling rate is heterogeneous or unstable, caused by operating-system delays, irregular I/O reads, or wireless communication instabilities. 

Beyond sensor-to-sensor synchronization, for datasets that provide a video recording, synchronizing the recording with the collected data is essential for activity annotation. 
Video recordings also raise participant-privacy concerns that must be addressed independently of synchronization, since any identifiable content needs to be anonymized before data release. 
Both aspects, annotation and privacy, remain underexplored in tools that release their collection pipeline.

The former (annotation) is recognized as one of the most costly stages in building a HAR dataset, as it relies on manual labeling subject to disagreement between annotators and to interpretation bias~\cite{demrozi2023comprehensive}. 
Tools that synchronize the sensor signal with the corresponding video reduce this subjectivity, but they are rare among works that release their collection tooling. 
The latter (participant privacy) is another aspect that is rarely detailed. 
When addressed, anonymization falls on the sensor signal itself~\cite{stisen2015smart}, while any recorded video remains without fully validated auditing.

Motivated by these gaps, we present \toolkitname, an open-source toolkit for building multimodal datasets that integrates, in a single pipeline, synchronized collection across multiple smartphones, server-side data processing and validation, video anonymization, and supervised annotation. 
\toolkitname has been validated with six devices and 45 sensor channels in total (five devices $\times$ three sensors $\times$ three axes) in a single collection session, with synchronization experimentally evaluated at up to 100\,Hz, and covers the data flow end to end, from synchronized acquisition to anonymization and labeling. Although developed in the context of HAR, its components can be reused in other scenarios.

The main contributions of this work are:

\begin{itemize}

    \item \textbf{\toolkitname}, an open-source toolkit for collecting multimodal datasets that integrates multiple devices with automatic synchronization among them, including a device dedicated to video recording and an annotator device, whose raw data are centralized, processed, and organized in a standardized repository on the server.

    \item \textbf{\toolkitnameshort-App}, an Android application that acquires data from multiple sensors and devices. 
    On each device, the app estimates the offset between the local and server clocks, then applies it to the recorded timestamps, a synchronization mechanism based on Cristian's algorithm~\cite{cristian1989probabilistic}.
    \item \textbf{\toolkitnameshort-Server}, a server-side application that centralizes, validates, and processes the collected data, organizing it into a standardized repository. The synchronization enabled by the app and the server was experimentally validated with an absolute mean lag of up to 3.75\,ms between any two devices and with no relative drift observed over the evaluated collection.

    \item \textbf{\toolkitnameshort-Masking-Studio}, a video face-anonymization application that combines automatic detection (with support for ONNX, MediaPipe, and Ultralytics models) and manual auditing, reaching 94.59\% masking coverage on a validation with 25 videos. 

    \item \textbf{\toolkitnameshort-Labeler}, an annotation interface that enables manual activity labeling on the sensor signal synchronized with the corresponding video, exporting the annotated activity change points as CSV files from which labeled temporal segments can be derived for machine learning pipelines.

    \item \textbf{\toolkitnameshort-Viewer}, a visualization interface syncronized with \toolkitnameshort-Labeler that displays the sensor signals, the video, and the produced segments labels all together. 
    While the labeler is used to view and annotate, the viewer is focused on inspection and also provides consolidation of multiple annotations into a consensus.

\end{itemize}

Beyond HAR, the components of \toolkitname can be reused independently or combined in other multimodal data collection workflows. \toolkitnameshort-App and \toolkitnameshort-Server are agnostic to the target task or application and can support experiments requiring synchronized acquisition from multiple mobile devices. By relying on standard Android APIs, the acquisition software can be used on smartphones from different manufacturers. In addition, \toolkitnameshort-Masking-Studio can be applied to video datasets in which participant privacy must be preserved, while \toolkitnameshort-Labeler and \toolkitnameshort-Viewer can support the annotation and inspection of temporally aligned events or segments. Therefore, although HAR motivates the development and validation presented in this work, the toolkit is designed as a general infrastructure for synchronized multimodal data collection, processing, and inspection.

The remainder of this text is organized as follows. 
Section~\ref{sec:related-work} compares tools and applications available for sensor data collection and positions \toolkitname with respect to the literature. 
Section~\ref{sec:toolkit} describes in detail the five components of the proposed toolkit. 
Section~\ref{sec:validation} presents the anonymization and synchronization validation experiments. 
Finally, Section~\ref{sec:conclusion} presents the conclusions and future directions of this work.

\section{Related Work}
\label{sec:related-work}

Several tools for collecting and annotating smartphone sensor data have been released in the literature. 
We organize the related work into two groups: 
(\textit{i}) the first gathers research papers that, in addition to a dataset, released their collection tooling, whether a dedicated application or processing scripts, and 
(\textit{ii}) The second gathers collection applications available for download, with a focus on applications published on the official Android stores and with evidence of wide adoption, measured by the number of downloads or by their use reported in papers. 
Table~\ref{tab:related} compares the two groups with the proposed toolkit along a common set of functionalities.

\subsection{Tools presented in research papers}

Most works release the dataset accompanied only by light tooling, typically conversion or pre-processing scripts, and not the collection tool itself. 
This is the case of UCI~\cite{anguita2013public}, which provides a Python package for reading, and of TNDA-HAR~\cite{yan2021tndahar} and HARSENSE~\cite{choudhury2021harsense}, which release pre-processing and machine-learning scripts. 
In this scenario, the data processing can be reproduced, but the collection process remains poorly documented or is not released as a tool. 
Few works go beyond scripts and release a complete collection and annotation tool.

Most existing collection setups rely on a single smartphone equipped with inertial sensors, such as UCI~\cite{anguita2013public} and WISDM~\cite{kwapisz2011activity}. Other datasets use proprietary applications running on a single device under less controlled conditions, such as RealLifeHAR~\cite{garciagonzalez2020public}. Simultaneous acquisition from multiple devices is less common, with examples including, four devices in SHL~\cite{Gjoreski2018University}, five smartphones distributed across the body in the work of Shoaib \etal~\cite{Shoaib2014Fusion}, and up to seven body-worn smartphones in RealWorld~\cite{sztyler2016onbody}. However, as discussed next, a higher device count alone does not solve the difficulties of validating synchronization or reusing the collection setup across studies.

In contrast, some works favor the scale of the collection at the expense of experimental control. 
The public, multi-sensor ExtraSensory dataset~\cite{vaizman2017recognizing} gathers smartphone and smartwatch data collected during the users' daily activities and labeled at recording time or later. 
This strategy increases the scale and naturalness of the data, but it also introduces additional challenges for validating the labeling. 
When standardizing several HAR datasets, the authors of DAGHAR~\cite{napoli2024benchmark} found signal irregularities that could not be fully explained due to missing collection metadata. 
In RealWorld~\cite{sztyler2016onbody}, for example, a non-negligible portion of the data does not match the nominal 50\,Hz sampling rate reported by the authors, with no information available to confirm the cause. 
Although RealWorld provides video of the activities, it is not used to verify the consistency of the recordings, and the absence of an external annotator hinders this checking. 
In this respect, the annotation interface of \toolkitname aims to support this verification by tying the labeling to direct observation of the sensor signal synchronized with the corresponding video.

Moreover, collecting data from multiple devices or modalities introduces the problem of temporal synchronization, \ie, establishing a common time reference that allows samples recorded by different devices or data streams to be aligned. The reviewed works adopt different strategies for this purpose. RealWorld~\cite{sztyler2016onbody}, SHL~\cite{Gjoreski2018University}, and OPERAnet~\cite{bocus2022operanet} use the Network Time Protocol (NTP) network-based time synchronization, whereas UCI~\cite{anguita2013public}, WISDM~\cite{kwapisz2011activity}, and RealLifeHAR~\cite{garciagonzalez2020public} employ a single-device setup and, hence, do not require cross-device clock alignment. 
Other datasets adopt more specific procedures. 
CAPTURE-24~\cite{chan2024capture}, for example, synchronizes its wearable devices through external software over USB and applies post-collection corrections supported by visual inspection, while ExtraSensory~\cite{vaizman2017recognizing} relies on Bluetooth pairing and communication between devices without reporting a network-based clock synchronization protocol. 
Other works such as TNDA-HAR~\cite{yan2021tndahar} do not specify a synchronization protocol.

A related question is how often the time offset is updated. 
In distributed smartphone-based capture systems, it is common practice to estimate each client's clock offset only once, at the start of the session, and keep it fixed. 
Ansari \etal~\cite{ansari2019wireless} adopt this policy for capture with multiple smartphones and report that the clocks remained stable over one hour of recording, with a new synchronization being necessary only for much longer sessions, such as time-lapses. 
The toolkit presented in this work follows a similar fixed-offset approach during
recording. Each device periodically queries
a shared server clock before acquisition,
and the estimated offset is frozen at
recording start and applied throughout
the collection.

Outside the smartphone-based HAR domain, the multimodal OPERAnet dataset~\cite{bocus2022operanet} applies NTP synchronization at a larger scale of modalities, involving Wi-Fi signals, passive radar, and Kinect cameras synchronized to the same local NTP server. 
The resulting synchronization accuracy below 20\,ms across all modalities demonstrates the feasibility of NTP-based synchronization in a scenario with multiple modalities and heterogeneous devices. 

Some works go further and also synchronize the video with the sensor data.
SHL~\cite{Gjoreski2018University} identifies the same event in the video and in the inertial signals to align them and records images from a body camera at fixed intervals to create a time-lapse.
Although SHL was collected from multiple users, the openly downloadable release is limited, with access to the complete collection requiring an additional subscription request. 
CAPTURE-24~\cite{chan2024capture}, in turn, combines an accelerometer with a wearable camera that captures one frame every 20 seconds and uses this visual record to support post-collection annotation and temporal correction. 
However, the publicly released dataset contains the annotated accelerometer data but does not include the body-camera images.
Our toolkit differs by keeping the recorded video, at 30 frames per second, synchronized with all devices and by bringing a dedicated annotator for this alignment.

Another collection that brings wearable sensors and synchronized video together is Opportunity++~\cite{ciliberto2021opportunity}, an extension of the Opportunity dataset. 
The tools employed by the authors of Opportunity++~\cite{ciliberto2021opportunity} follow another post-processing strategy, aligning video-derived information with the original sensor streams through timestamps and temporally associated annotations.
In it, video recordings and skeleton-tracking data are synchronized to the original time series recorded by a body capture suit, releasing the multimodal signal together with annotations organized in multiple tracks. 
From a privacy standpoint, the work mitigates participant exposure through automatic pixelation of a region around the face delimited by a point detected via OpenPose. 
However, unlike \toolkitname, Opportunity++ does not release a reusable collection application and the video anonymization is entirely automatic, without a human auditing mechanism. 
In addition, this anonymization uses OpenPose, an older approach, whereas YOLO-based pose estimators already surpass approaches of this kind, with higher accuracy and fewer parameters~\cite{maji2022yolo,tu2025hpyolo}, indicating more modern and efficient options. 
\toolkitname, in turn, offers a human auditing interface over the masking and releases the whole tool as open source with support for multiple models.

This scenario highlights that privacy protection remains largely focused on the sensor data. 
When addressed, it primarily concerns the anonymization of time-series signals, as illustrated by the autoencoder-based transformation frameworks proposed by Malekzadeh \etal~\cite{malekzadeh2020privacy} and Hajihassani \etal~\cite{hajihassani2022anonymizing}. 
These approaches use machine learning to transform sensor data while limiting the inference of sensitive attributes, whereas the visual information captured during data collection remains unprotected. 
The proposed toolkit extends privacy protection to the visual modality by incorporating semi-automatic video anonymization and human auditing of the masking applied to each participant.

\subsection{Applications available for download}

The second group gathers sensor-logging applications published on smartphone official app stores and widely adopted, some already cited directly in scientific works. 
Sensor Logger~\cite{sensorloggerKelvinchoi2025}, with more than 100k downloads on the Google Play Store\footnote{
\url{https://play.google.com/store/apps}}, records accelerometer, gyroscope, GPS, and audio, including on Wear OS watches, and the Physics Toolbox Sensor Suite~\cite{physicstoolboxVieyrasoftware2025}, with more than 1 million downloads, is widely used in teaching and research to collect and export data in Comma Separated Value (CSV) format. 
These numbers confirm that smartphone collection via applications is a consolidated practice. 
Even so, these applications usually store the recordings only on the smartphone itself, without a server-side stage to centralize, validate, and process the data, and most do not support multiple devices, do not record synchronized video, do not offer annotation, and do not handle image anonymization.

\subsection{Positioning of the proposed toolkit}

Bringing the two groups together, the related works advance along isolated axes, but none integrates them, as Table~\ref{tab:related} summarizes. 
With respect to the number of devices, the literature typically operates with one to four devices, smartphones or loggers, whereas the proposed toolkit has been proved to work with up to six devices, including one device that records the video and one that constitutes a dedicated annotator.
For temporal synchronization, \toolkitname uses an implementation of Cristian's algorithm~\cite{cristian1989probabilistic}: before each recording, every device estimates the offset between its local clock and the server clock, compensating for half of the network round-trip time, and applies this offset to the collected data, establishing a common server-based time reference across the participating devices and complements this clock alignment with an observable synchronization event used during validation. This enables the sensor streams, annotations, and recorded video to be jointly inspected after collection.
Regarding privacy, the literature focuses mainly on protecting signals and text, through machine-learning-based anonymization or de-identification techniques. 
\toolkitname extends this approach to multimodal data by incorporating video anonymization through Face Masking Studio, which combines computer-vision models with human auditing.
The additional tooling covers everything from the server setup and processing scripts, masking validation, and data visualization, which lets users inspect the synchronized signals, video, and annotations together for quality control.
Finally, the \toolkitname toolkit is released entirely as open source, covering end to end the flow of multimodal data collection and annotation, which can be used in different applications.

\begin{table}[!htpb]
    \centering
    \small
    \renewcommand{\arraystretch}{1.2}
    \setlength{\tabcolsep}{4pt}
    \caption{
        Tools released in papers and downloadable applications for sensor data collection, compared against the proposed toolkit along a common set of functionalities. 
        \emph{Multi-dev.} indicates support for simultaneous collection from multiple devices. \emph{Video} indicates that visual data are recorded as part of the collection procedure, and \emph{Annot.} indicates support for activity annotation. 
        \emph{Sync. method} describes the method used for synchonization. 
        \emph{Face anon.} indicates mechanisms for anonimyzing participant identity in recorded video, and \emph{Open src.} indicates that the collection tooling is released as open source.
        \label{tab:related}
    }
    \begin{tabular}{@{}lllllll@{}}
        \toprule
        \textbf{Work / App} & \textbf{Multi-dev.} & \textbf{Video} & \textbf{Annot.} & \textbf{Sync. method} & \textbf{Face anon.} & \textbf{Open src.} \\
        \midrule
        \multicolumn{7}{@{}l}{\textit{Tools released in research papers}} \\
        \cmidrule{1-7}
        UCI~\cite{anguita2013public}                  &        &        &        &  Local clock      &        &        \\
        WISDM~\cite{kwapisz2011activity}              &        &        & \cmark &  Local clock      &        &        \\
        RealLifeHAR~\cite{garciagonzalez2020public}   &        &        & \cmark &  Local clock      &        &        \\
        RealWorld~\cite{sztyler2016onbody}            & \cmark & \cmark &       & NTP &        &        \\
        TNDA-HAR~\cite{yan2021tndahar}                & \cmark &        &        &  Not Specified      &        &        \\
        SHL~\cite{Gjoreski2018University}             & \cmark & \cmark & \cmark & NTP &        & \cmark \\
        CAPTURE-24~\cite{chan2024capture}             & \cmark & \cmark & \cmark &  USB + post-processing      &        & \cmark \\

        ExtraSensory~\cite{vaizman2017recognizing}    & \cmark &        & \cmark &  Bluetooth     &        & \cmark \\
        OPERAnet~\cite{bocus2022operanet}             & \cmark & \cmark & \cmark & NTP &        &        \\
        Opportunity++~\cite{ciliberto2021opportunity} & \cmark & \cmark & \cmark &  Post-processing timestamps      & \cmark &        \\
        \midrule
        \multicolumn{7}{@{}l}{\textit{Popular applications available on smartphone app stores}} \\
        \cmidrule{1-7}
        Sensor Logger~\cite{sensorloggerKelvinchoi2025} 
                                                     & \cmark & \cmark & \cmark &        &        &         \\
        Physics Toolbox Sensor Suite~\cite{physicstoolboxVieyrasoftware2025}
                                                     & \cmark &        &        &        &        &         \\
        \midrule
        \textbf{\toolkitname (Ours)}                 & \cmark & \cmark & \cmark & Cristian's algorithm~\cite{cristian1989probabilistic} & \cmark  & \cmark \\
        \bottomrule
    \end{tabular}
\end{table}

The next section describes the \toolkitname toolkit.

\section{The \toolkitname Toolkit}
\label{sec:toolkit}

This section presents the design and implementation
of \toolkitname. We first discuss the main challenges
of multimodal data collection, particularly device
heterogeneity and temporal synchronization, alongside
the requirements for data curation. We then introduce
the toolkit architecture and its data workflow,
followed by a detailed description of the five
components: the mobile acquisition application,
the server-side infrastructure, and the tools for
video anonymization, annotation, and inspection.

\subsection{Challenges in Multimodal,
Multi-Device Data Collection}
\label{ssec:sync-challenges}

\begin{figure}[!htpb]
    \centering
    \includegraphics[width=0.6\linewidth]{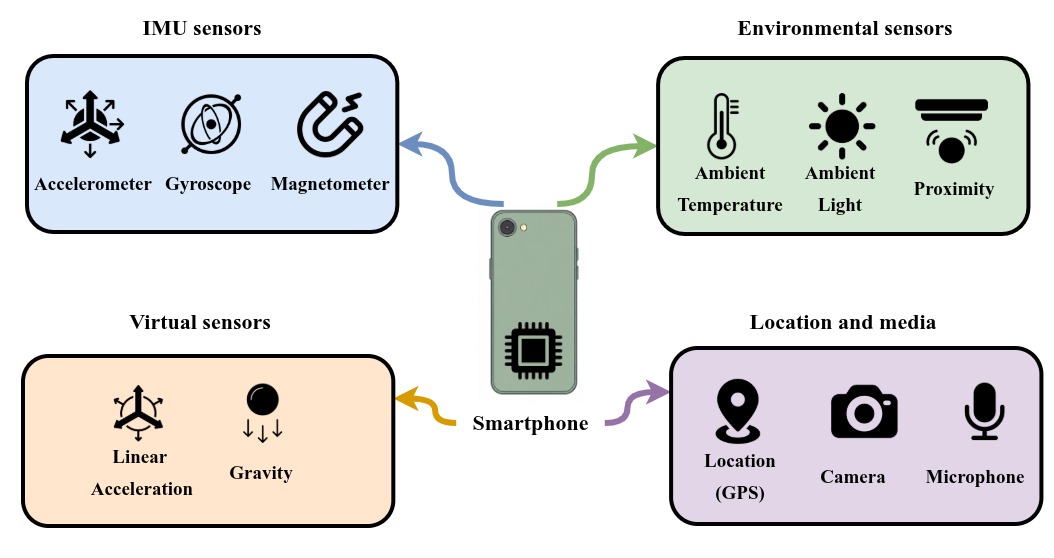}
    \caption{
        Overview of smartphone sensing modalities,
grouped into IMU (Inertial Measurement Unit), virtual, environmental,
and location and media sources. The availability
of individual sensors depends on the smartphone
hardware and operating system.
        \label{fig:MobileX_sensor_diagram}
    }
\end{figure}

With the incorporation of a broad set of physical and virtual sensors, smartphones have become general-purpose sensing platforms~\cite{lane2010survey}. Figure~\ref{fig:MobileX_sensor_diagram} illustrates examples of different sensors available
on smartphones. These sensors can be grouped into IMU (accelerometer, gyroscope, and magnetometer); virtual (linear acceleration and gravity);
environmental (ambient temperature, ambient light, and proximity); location; and media sources, such as the camera and microphone. The availability of these modalities and
their supported sampling rates may vary
across smartphone models and manufacturers. Although HAR is grounded in inertial sensing,
complementary modalities and multiple body positions enrich the information available to the models, as discussed in Section~\ref{sec:introduction}.
Exploiting these multiple data streams, however, requires a common and reliable time base across all channels, which makes synchronization a central challenge of data collection.

Within a single device, the sampling frequency requested by collection applications is only a hint to the operating system, and the actual rate further varies with the device model and the sensor drivers~\cite{stisen2015smart},
which is consistent with the irregularities observed in public datasets, described in Section~\ref{sec:related-work}. In addition, sensor events are timestamped according to the time elapsed since the device booted
rather than a universal clock, whereas camera frames may rely on a time reference of their own, depending on the hardware. Therefore, even aligning inertial data with the video recorded on the same smartphone requires converting between 
distinct time bases.

Across devices, synchronization is even more complex, since each smartphone has an independent local oscillator with its own initial offset and drift rate, which cause the clocks to diverge over time ~\cite{cristian1989probabilistic}.
Network-based correction, in turn, is limited by the variability of wireless latency and by the asymmetry between uplink and downlink delays. When these errors are not mitigated during acquisition, they propagate to the fusion of different body positions and to the transfer of video-annotated labels to the signals of each device. These acquisition challenges also affect the subsequent curation of multimodal datasets. Sensor recordings must be checked for inconsistencies, video-assisted annotation requires temporal correspondence between modalities, and identifiable video content must be anonymized before public release. Addressing these challenges requires
a collection workflow that combines configurable
acquisition, temporal alignment, data quality
control, privacy preservation, and annotation.
The following section presents the architecture
of \toolkitname and how its components support
these requirements.

\subsection{System Architecture and Data Workflow}
\label{ssec:toolkit-architecture}

To address the challenges outlined in
Section~\ref{ssec:sync-challenges}, we developed \toolkitname, a toolkit that integrates multi-device acquisition, server-side processing, privacy preservation and annotation into a single pipeline. The proposed toolkit consists of five integrated components: 
(\textit{i}) a mobile data collection application, 
(\textit{ii}) a server-side processing application, 
(\textit{iii}) an automatic face masking tool, accompanied with a manual inspection mechanism for validation and correction, 
(\textit{iv}) an annotation interface, and finally
(\textit{v}) a visualization interface.

\begin{figure}[!htpb]
    \centering
    \includegraphics[width=\linewidth]{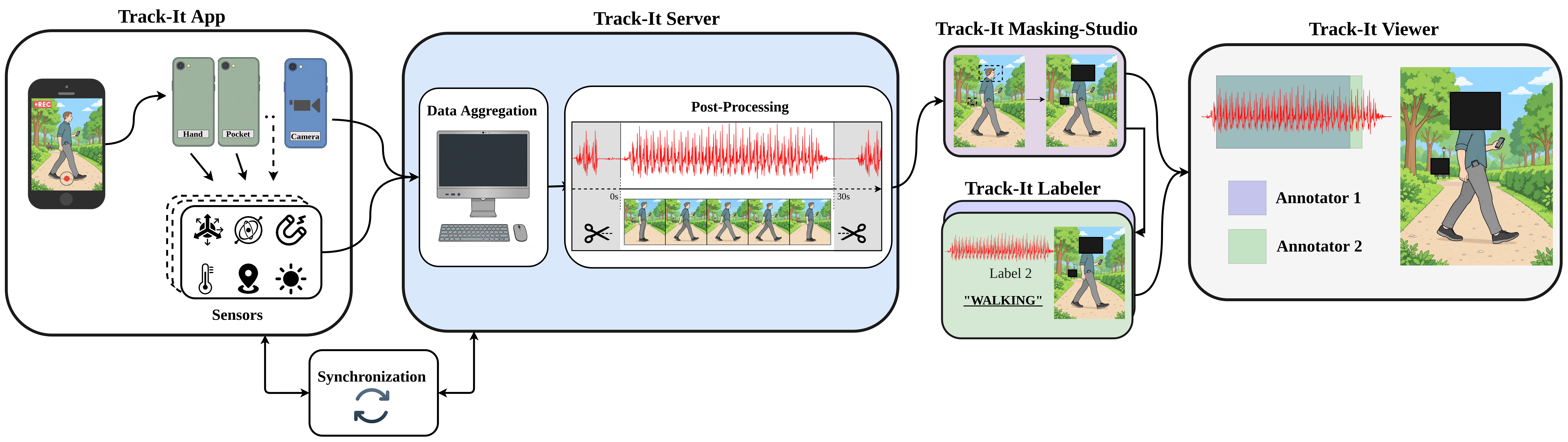}
    \caption{
        \toolkitname diagram including a mobile data collection application, a server-side processing, a face masking tool, an \GLRM{Jupyter-based} annotation interface, and an \GLRM{web} interface for final data validation from multiple annotators and general synchronized data inspection.
        \label{fig:MobileX_framework_diagram}
    }
\end{figure}

The overall architecture and the data flow
between these components are illustrated in
Figure~\ref{fig:MobileX_framework_diagram}. The following paragraphs summarize the role of each component in the complete workflow, and their detailed implementations and functionalities are described in the subsequent subsections.

For data acquisition, the mobile Android application (\toolkitnameshort-App) is responsible for acquiring and storing multimodal sensor data, including video and measurements from inertial and environmental sensors. 
The app has configurable parameters such as sensor sampling frequency, labels indicating device placement, session duration, and pre-collection delay. 
To ensure consistency across smartphones, the app allows users to save session configurations on the server and load them on the other smartphones. 
To establish a reliable time reference, the app uses Cristian's algorithm to estimate its offset from the server clock while the collection screen is open, freezes this value at the start of the recording, and applies it throughout the data collection process. 
In addition, it provides a post-collection data quality report through on-screen statistics, including sample counts, invalid entries, and timing consistency.

The server (\toolkitnameshort-Server) acts as the core of the data collection system, operating in two main phases: a Node.js Session Setup and Data Aggregation REST API, and a Python-based post-processing pipeline. 
It manages data collection sessions configurations, exposes the time reference that each device queries to compute its clock offset, removes incomplete records, trims the sensor data to the video interval, and structures the files into a standardized repository format. 
A complementary visualization application is also provided, allowing users to visualize the session multi-axis sensor data synchronized with the video right after data collection is performed. 
This interface is different from the HIAAC-Rec-Viewer, as it is only used to present the data to the user right after data collection, in order to request their consent for its use. 

Together, \toolkitnameshort-App and \toolkitnameshort-Server establish a common time reference for the collected data through three steps: 
(\textit{i}) converting sensor timestamps to the device's local clock,
(\textit{ii}) correcting the time offset between each device and the server, and
(\textit{iii}) aligning the processed data with the video timeline.
These steps are detailed in Sections~\ref{ssec:smartphone-app} and~\ref{sec:server-infrastructure}. 
The first two steps run on each smartphone, before and during the recording, whereas the third is performed by the server after the upload.

Once the data is processed by the server, each recorded video is anonymized with \toolkitnameshort-Masking-Studio, a local tool designed to track and mask faces to ensure privacy, which the server calls automatically for a first masking pass.
It allows automatic face tracking using deep learning models, followed by manual corrections, allowing users to create, delete, or move face bounding boxes. 
As a result, a masked video is generated, with all faces of subjects that appear in the video anonymized.

The web-based annotation interface (\toolkitnameshort-Labeler) offers an interactive interface for manual labeling of synchronized time series and corresponding video segments. 
It enables precise tagging of activities and exports annotations as CSV files, a format compatible with machine learning pipelines. 
As the annotation process is also one of the most important parts of dataset construction, the interface enables the creation, visualization and refinement of timestamp annotations on time series signals. 
Annotations can be generated with new labels by following either the activity by video and/or by sensor signal. 

For data inspection, \toolkitnameshort-Viewer is a generalized interface that shows the synchronized data, allowing the user to check sensors data in conjunction with the labels and the corresponding masked video. 
It also offers an optional feature of label processing, showcasing, for instance, consensus or majority among all the different annotations, enabling it to be exported into a new set of timestamps.

Together, these components cover the full pipeline, from synchronized multi-device collection to anonymized and annotated data, and can be used both in the laboratory and in real-world settings. The components communicate through common file formats, allowing the output of one stage to serve directly as the input to the next. This file-based design also makes the toolkit modular: each component can be used independently when the required inputs are available. For example, \toolkitnameshort-Masking-Studio can process any MP4 video, while \toolkitnameshort-Labeler and \toolkitnameshort-Viewer can operate on sensor data stored in CSV files together with videos acquired using external tools.
A detailed description of these components is presented in the following subsections.

\subsection{\toolkitnameshort-App: A mobile data collection application}
\label{ssec:smartphone-app}

The smartphone application integrates a background sensor data acquisition system with an interactive data collection interface, designed for multi-device and multi-sensor synchronized experiments. 
Its architecture is composed of three integrated modules that work cohesively to ensure reliable and synchronized data capture across multiple devices: Data Collector UI, Sensors Service, and Data Collector Service.

The Data Collector UI enables researchers to configure experiment sessions through comprehensive sensor selection and parameter specification. 
As illustrated in Figure~\ref{fig:app_config1}, the collector can configure session metadata by filling out a form with the project name, user identification, activity label, device placement locations, recording duration and an optional scheduled start time. 
Once the session is configured, the same setup can be easily shared and reused across different smartphones. 
The interface provides intuitive controls for selecting the array of sensors and their frequencies. 
As shown in Figure~\ref{fig:app_config2}, the sensors are grouped as in the
interface: IMU sensors (accelerometer, gyroscope, and magnetometer), virtual
sensors (linear acceleration and gravity), environmental sensors (ambient temperature, luminosity, proximity), and location (GPS). Additionally, the application integrates camera video recording. Sensor availability may change depending on the device used.

\definecolor{myBlack}{RGB}{0,0,0}
\newcommand{\blackcircle}[1]{%
  \tikz[baseline=-0.7ex]\node[shape=circle, fill=myBlack, inner sep=1.0pt, text=white, font=\bfseries\small] {#1};%
}
\newcommand{\blackcircleS}[1]{%
  \tikz[baseline=-0.7ex]\node[shape=circle, fill=myBlack, inner sep=1.0pt, text=white, font=\bfseries\scriptsize] {#1};%
}

\begin{figure}[htbp]
    \centering
    \hfill 
    \begin{subfigure}[b]{0.3\textwidth}
        \centering
        \includegraphics[width=\textwidth]{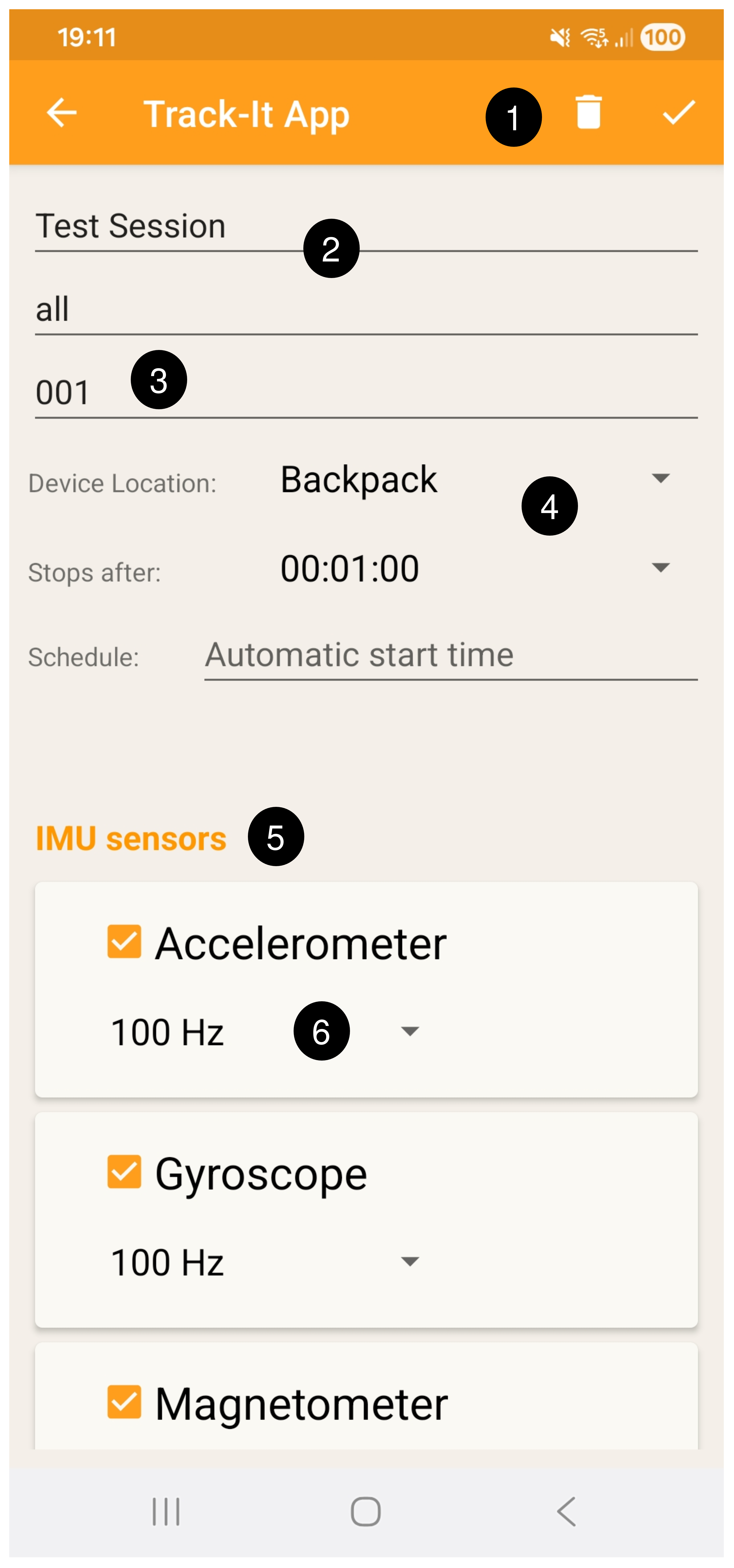}
        \caption{Session metadata configuration}
        \label{fig:app_config1}
    \end{subfigure}
    \hfill
    \begin{subfigure}[b]{0.3\textwidth}
        \centering
        \includegraphics[width=\textwidth]{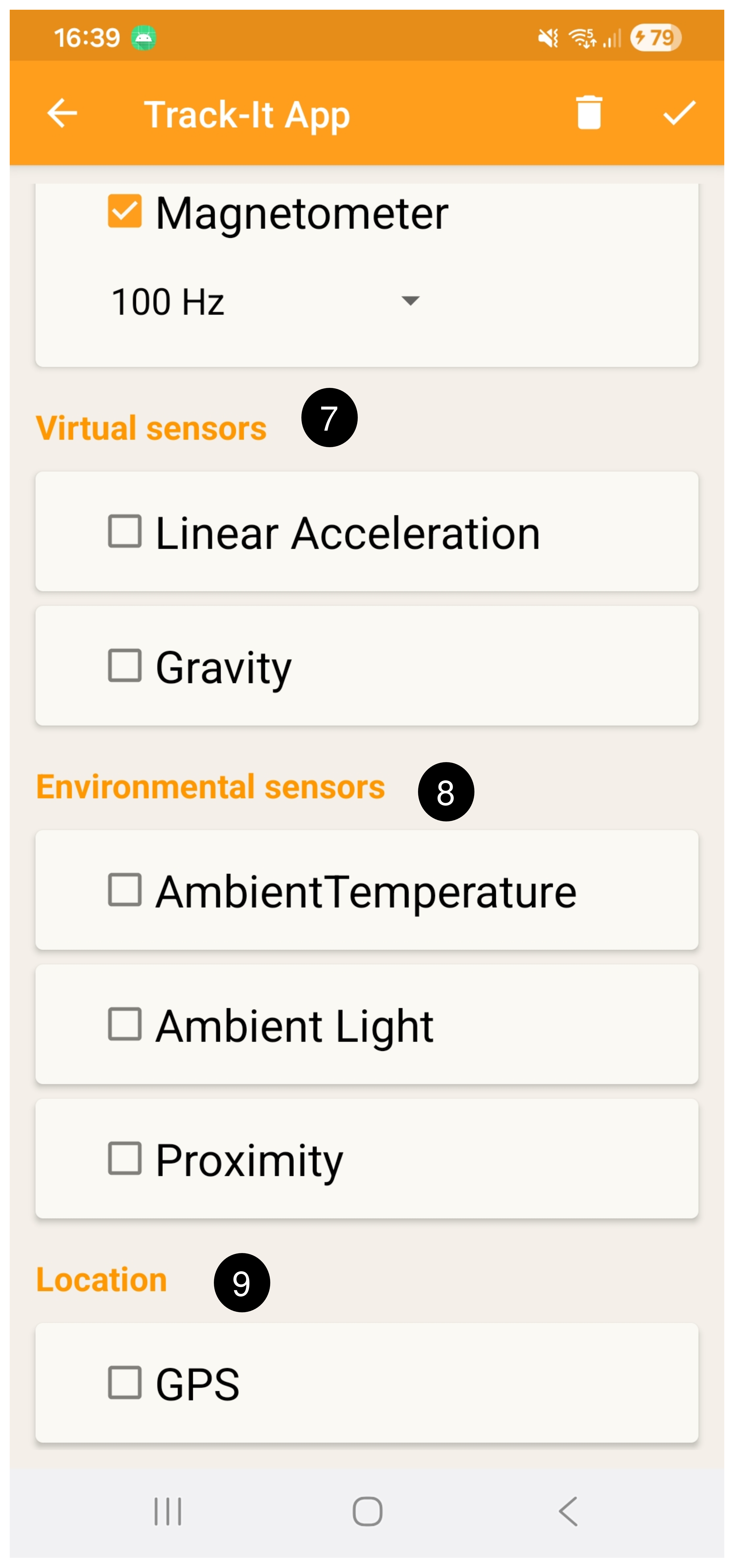}
        \caption{Sensors array selection}
        \label{fig:app_config2}
    \end{subfigure}
    \hfill 
    \begin{subfigure}[b]{0.3\textwidth}
        \centering
        \includegraphics[width=\textwidth]{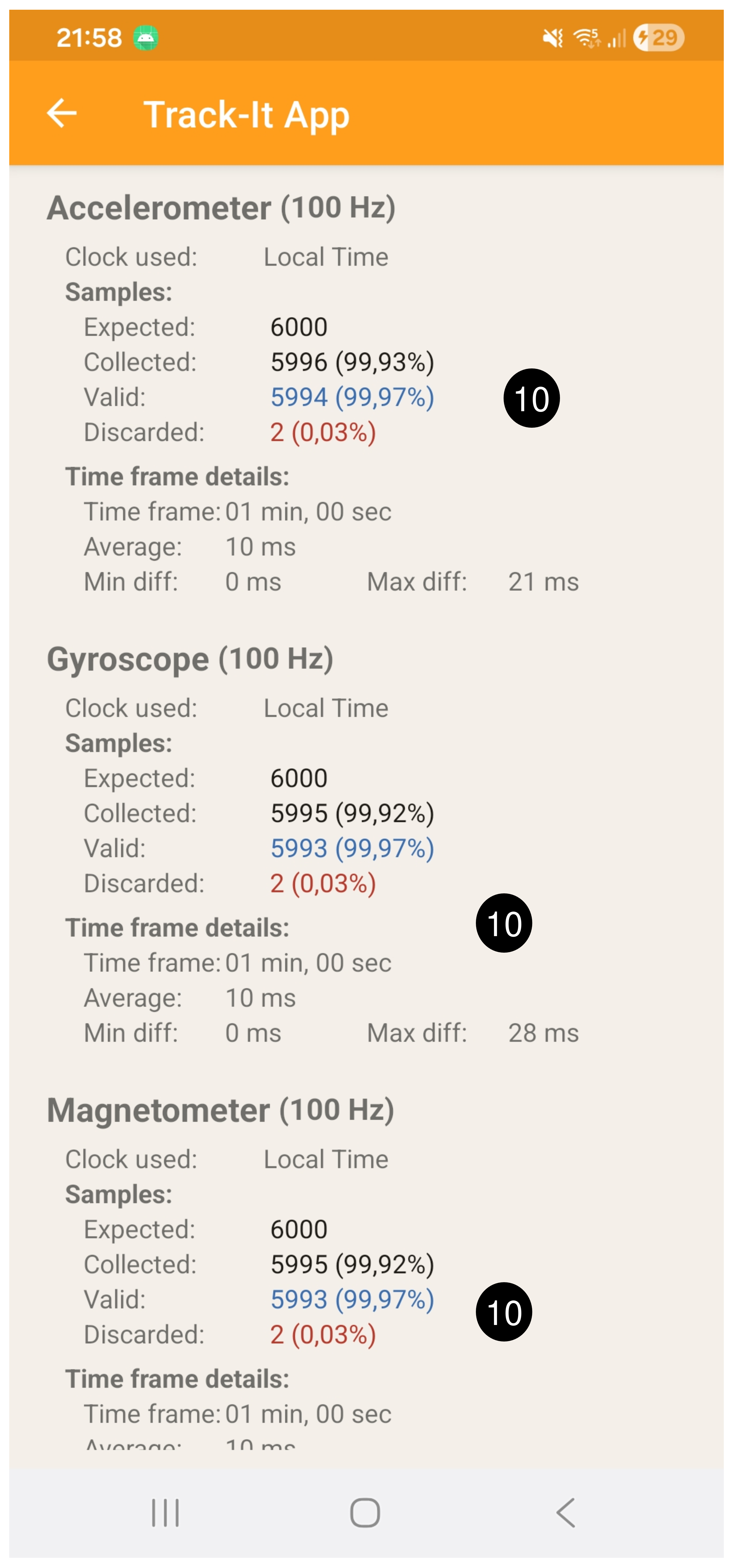}
        \caption{Data statistics}
        \label{fig:app_stats}
    \end{subfigure}
    \hspace*{\fill} 
    
    \caption{
        The user interface of the mobile data collection application, showing the session setup (a), sensor configuration (b), and session data statistics (c):
        \protect\blackcircle{1} Toolbar actions to load a session configuration from the server and save the current one,
        \protect\blackcircle{2} Session title,
        \protect\blackcircle{3} Activity label and user ID,
        \protect\blackcircle{4} Device location, followed by the recording duration
        and an optional automatic start time,
        \protect\blackcircle{5} IMU sensors group with the enabled sensors,
        \protect\blackcircle{6} Per-sensor sampling frequency selector,
        \protect\blackcircle{7} Virtual sensors list,
        \protect\blackcircle{8} Environmental sensors list,
        \protect\blackcircle{9} Location,
        \protect\blackcircle{10} Per-sensor statistics of expected, collected, valid, and discarded samples, with the clock reference used.
        \label{fig:app_prints}
    }
\end{figure}

The Sensors Service directly interfaces with Android sensor APIs, registering each selected sensor at the fastest rate supported by the hardware and keeping its most recent reading. For each configured sensor, a dedicated high-priority thread retrieves this reading at the user-defined sampling frequency (\eg, every 10\,ms for 100\,Hz), so that the output stream follows the configured rate. The service uses Android Interface Definition Language (AIDL) to support efficient inter-process communication.

This module also performs the first synchronization stage, described in Section~\ref{ssec:toolkit-architecture}, which places all the measurements of a device on a single local time base, the device wall clock. Sensor events are timestamped by the hardware relative to the device boot, so each event timestamp $t_{\mathrm{event}}$ is converted as $t_{\mathrm{wall}} = t_{\mathrm{now}} + (t_{\mathrm{event}} - t_{\mathrm{boot}})$, where $t_{\mathrm{now}}$ and $t_{\mathrm{boot}}$ are the wall-clock time and the time since boot read when the event is received. For the video, the app registers the start and end times on the same clock when the camera API reports the start and the end of the recording, and stores them in a metadata file together with the MP4 file.

The Data Collector Service operates independently of the UI state and of system interruptions, and records the session data: it receives each reading from the Sensors Service, marks a reading retrieved more than once as invalid, so the number of valid samples also depends on the actual sensor rate, as reported in Figure~\ref{fig:app_stats}, and buffers the samples in memory before writing them in batches to a local database, from which the CSV files are exported.

The service also completes the second synchronization stage, which aligns the devices to a common reference, the server clock. While the collection screen is open and no recording is running, each device requests the server time over HTTP every two seconds and estimates the offset between its wall clock and the server clock, compensating for half of the network round-trip time, following Cristian's algorithm~\cite{cristian1989probabilistic}. At the start of the recording, this offset is frozen and added to every sensor timestamp and to the video start and end times, so all the streams of the device share the server time base, and each CSV row keeps both the local and the server-based timestamps. The offset is not updated during the recording, since continuous requests could disturb the collection through network latency or packet loss, and avoiding them also saves battery and system resources. If the server cannot be reached, the app keeps the local clock, warns the user on screen, and the statistics page reports which clock was used.

To ensure quality assurance, researchers can access a detailed statistics page, shown in Figure~\ref{fig:app_stats}. 
After recording, this page summarizes the collected sensor data, displaying metrics for each sensor such as the clock used, expected versus collected samples, the percentage of valid and discarded samples, and sampling details (average, minimum, and maximum differences). 
The app computes \emph{Expected} as the configured sampling rate $f_s$ (Hz) multiplied by the elapsed recording time in seconds. 
It reports \emph{Collected} as a percentage of that expected count. 
Among the collected samples, a reading counts as \emph{Discarded} if it repeats the preceding timestamp or contains only zeros (except for the proximity and light sensors, where zero is valid). 
Discarded samples remain in the CSV with an \texttt{INVALID} flag, and all other collected samples count as \emph{Valid}. 
For example, the gyroscope in Figure~\ref{fig:app_stats} recorded 5,996 of 6,000 expected samples (99.93\%). 
Of the 5,996 recorded samples, 5,973 (99.62\%) were valid and 23 (0.38\%) were discarded. 
The app also reports the mean, minimum, and maximum intervals between consecutive
local timestamps in milliseconds.
Finally, upon completion of the session recording, the collected sensor data and video recordings can be uploaded to the server, upon user confirmation, for storage and further analysis.

\subsection{\toolkitnameshort-Server: A server-side processing application}
\label{sec:server-infrastructure}

The server provides a flexible backend infrastructure that manages the data pipeline from raw acquisition to structured storage. 
It operates through two distinct technical modules: a Node.js Session Setup and Data Aggregation server, and a Python-based post-processing pipeline. 
Together, these components support server-side functionalities, including centralized data storage, configuration distribution, data alignment, aggregation and automated processing, and session visualization.

\begin{figure}[!htpb]
    \centering
    \includegraphics[width=0.75\linewidth]{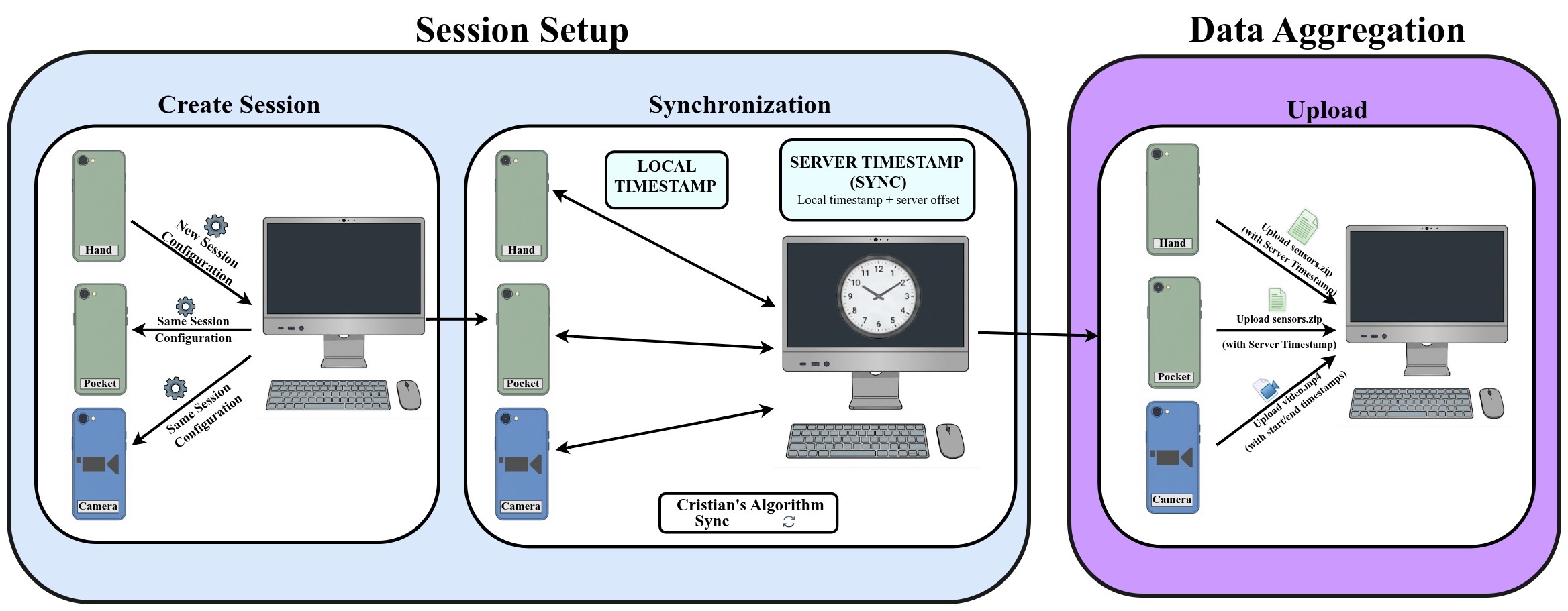}
    \caption{
        \toolkitnameshort-Server main processing pipeline showing the Session Setup stage (centralized configuration distribution and synchronization) and the Data Aggregation stage (multi-device media and sensor data upload).
        \label{fig:preprocessing}
    }
\end{figure}

Built on Node.js, the REST APIs manage sessions configurations, receive media uploads, and maintain a global reference time, as shown in Figure~\ref{fig:preprocessing}. 
Each device queries this reference through a dedicated HTTP endpoint and applies Cristian's algorithm, compensating for half of the round-trip latency, to compute its clock offset before the recording, as described in Section~\ref{ssec:smartphone-app}, so the server clock acts as the common time reference for all devices. 
Session configurations created on one device can also be saved to the server and distributed to other smartphones, ensuring consistency across multi-device studies while reducing setup time and configuration errors.

\begin{figure}[!htpb]
    \centering
    \includegraphics[width=0.6\linewidth]{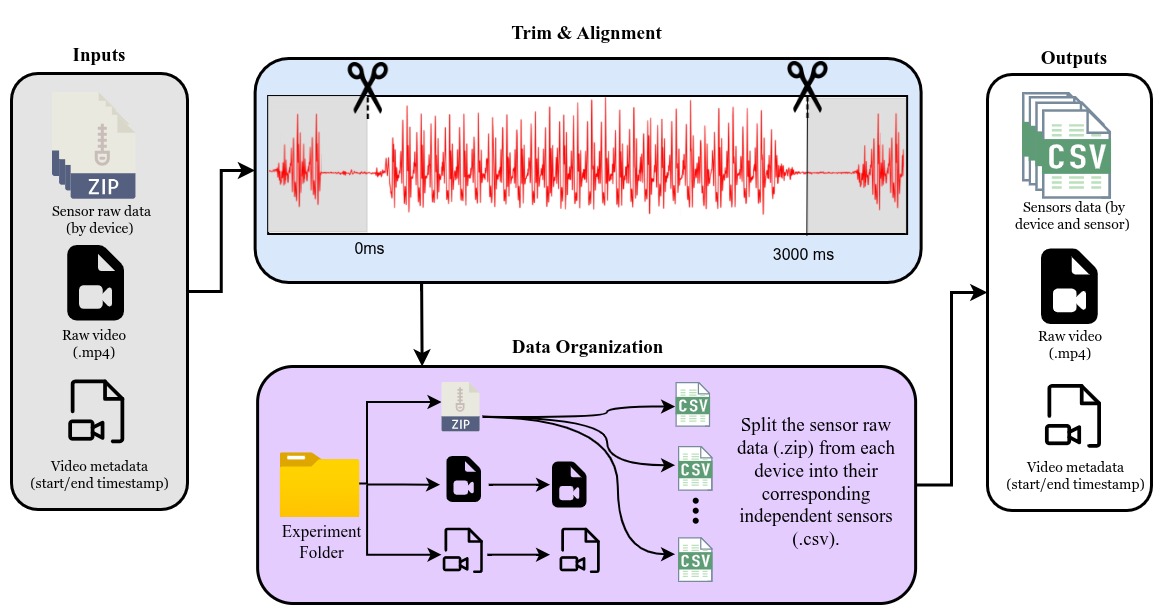}
    \caption{
        Post-processing server pipeline showing the main features, trimming out-of-bounds entries, aligning with video timestamp, and structuring session data.
        \label{fig:postprocessing}
    }
\end{figure}

After the raw data is uploaded, a Python-based post-processing pipeline is provided to handle and refine it. 
This module removes incomplete sensor records and discards the samples recorded before the start or after the end of the video.  
In this stage, the common timeline is shifted to the start of the video, so that sensor signals and video share the same time axis.
This alignment also allows the annotations produced by \toolkitnameshort-Labeler to be associated with the corresponding sensor measurements and video frames.
At the end, the pipeline also structures the raw inputs, splitting the data into individual CSV files for each sensor with the corresponding video files (recorded in MP4 format). 
The pipeline is depicted in Figure~\ref{fig:postprocessing}. 
Once the video and the sensor files of a session are processed, the pipeline also calls the \toolkitnameshort-Masking-Studio to run an automatic anonymization pass with the default model, filling the detected heads with a solid color, so the video presented to the participant is already masked (Section~\ref{sec:masking}).

The server infrastructure includes mechanisms to automatically organize recording sessions into standardized repositories. 
By allocating separated sensor records and videos into a structured directory format, it provides researchers with a consolidated and reliable view of the dataset. 
This modular organization ensures consistency across heterogeneous data sources and facilitates the independent use of the datasets for subsequent masking or annotation tasks.

\begin{figure}[!htpb]
    \centering
    \includegraphics[width=0.8\linewidth]{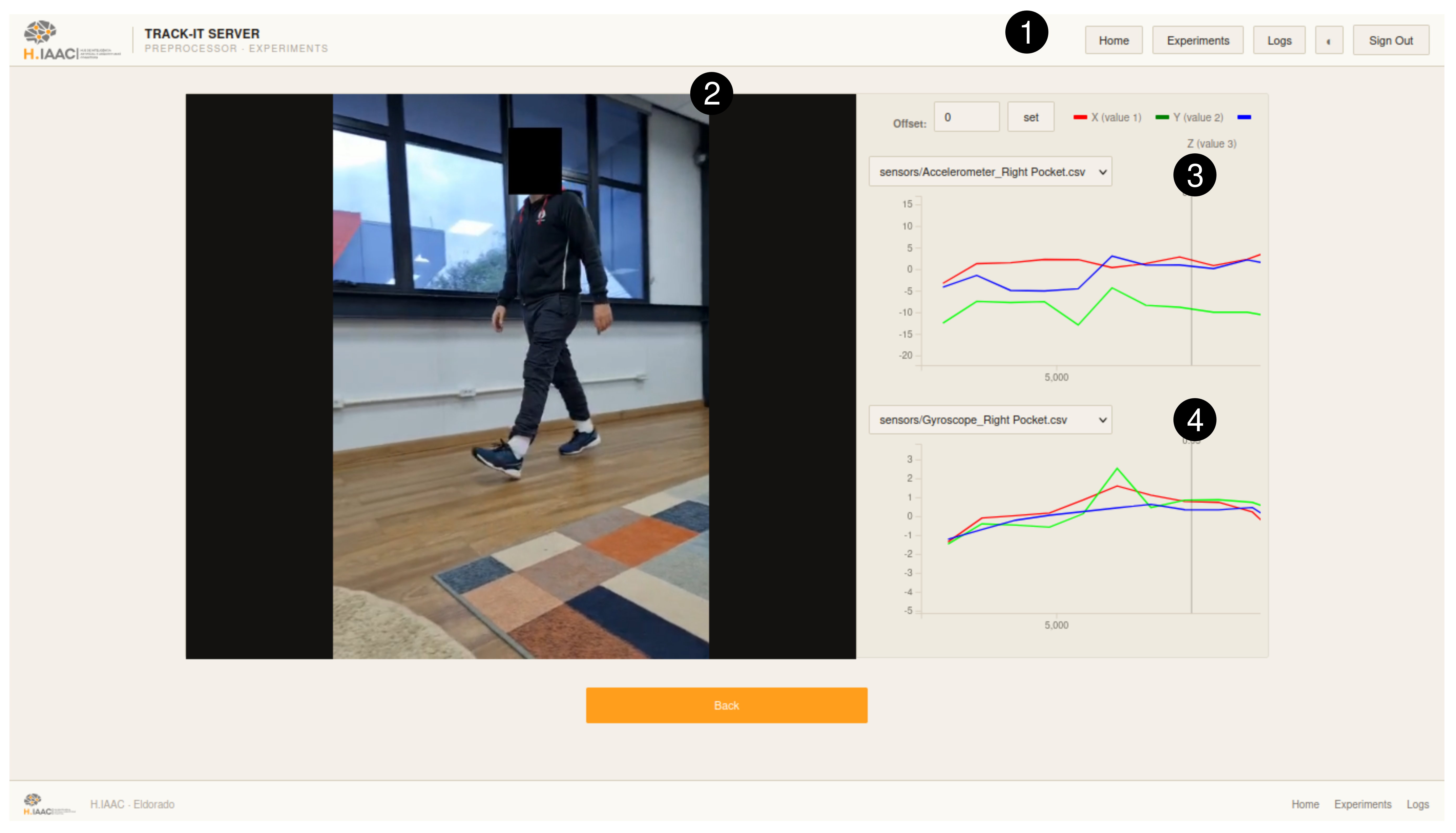}
    \caption{
        Server interface for session monitoring and data inspection. 
        The video was masked automatically using the \toolkitnameshort-Masking-Studio:
        \protect\blackcircle{1} Navigation bar with home, sessions list, login, theme toggle and sign out,
        \protect\blackcircle{2} Masked video of the selected session,
        \protect\blackcircle{3} Sensor file selector and chart (accelerometer), 
        \protect\blackcircle{4} Second sensor file selector and chart (gyroscope).
        \label{fig:server-interface}
    }
\end{figure}

To complement the processing pipeline, the server provides a Node.js and JavaScript-based web application for experiment monitoring and data inspection, as shown in Figure~\ref{fig:server-interface}. 
It lists the received sessions with their processing status, including the progress of the automatic anonymization, and gives access to the processing logs.
The graphic interface allows users to browse the session by user, select sensor signals, and corresponding video files to visualize the values in continuously and synchronized windows. 
Users can also move in time along the video and sensors, enabling visual inspection of the data content, tracking sessions records.
The application also manages user access with logins to protect confidential information and is frequently used to present the synchronized data to users immediately after collection to request their consent. 

\subsection{\toolkitnameshort-Masking-Studio: A face-anonymization application}
\label{sec:masking}

\begin{figure}[!htpb]
  \centering
  \includegraphics[width=0.7\textwidth]{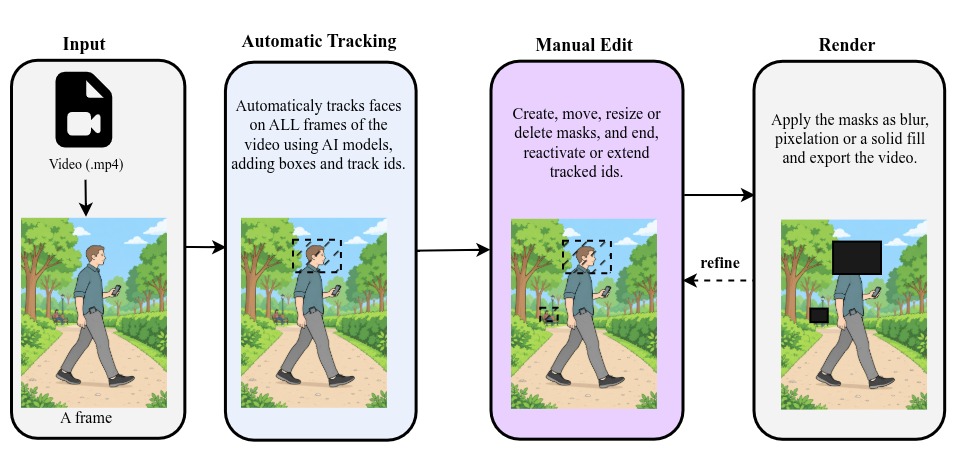}
  \caption{
    Diagram illustrating the face masking process, divided into four main stages: the original video file (Input), automatic face tracking across all frames using deep learning models (Automatic Tracking), manual audit and editing to fix errors and adjust tracking IDs (Manual Edit), and the final generation (Render), where masks are applied to export the anonymized file.
    \label{fig:masking-diagram}
  }
\end{figure}

After data collection, every recording is anonymized with \toolkitnameshort-Masking-Studio, a web-based video editing tool, which also accepts videos recorded outside the toolkit. 
An automatic pass performs an initial masking stage, followed by a manual review stage to fix remaining errors. 
A final step draws the masks onto the video and saves the anonymized file. 
Most of the masking work is automatic, and the user can always examine and correct the output before the final anonymized video is generated. 
This pipeline is illustrated in Figure~\ref{fig:masking-diagram}.

The tool is compatible with different face detection deep learning models, supporting Open Neural Network Exchange (ONNX), MediaPipe, and Ultralytics. 
We evaluated five models across four approaches with varying capabilities and sizes, as described in Table~\ref{tab:models}.

\begin{table}[htb]
    \centering
    \small
    \caption{
        Detection approaches evaluated at \toolkitnameshort-Masking-Studio.
        \label{tab:models}
    }
    \begin{tabular}{@{}llllll@{}}
        \toprule
        \textbf{Model} & \textbf{Detection} & \textbf{Params} & \textbf{Track} & \textbf{Target} & \textbf{Note} \\
        \midrule
        \texttt{MediaPipe}        & Face   & $\sim$0.1\,M  & no  & Face       & Frontal only\\
        \texttt{YOLOv11x-pose}    & Pose   & $\sim$58.8\,M & yes & Shoulders  & High parameter count \\
        \texttt{YOLOv26m-pose}    & Pose   & 21.5\,M       & yes & Shoulders  & Latest medium variant \\
        \texttt{YOLOv11m}         & Person & 20.1\,M       & no  & Upper body & Plain person detector\\
        \texttt{YOLOv7-tiny-head} & Head   & $\sim$6\,M    & yes & Head       & Fine-tuned for heads, default\\
        \bottomrule
    \end{tabular}
\end{table}

The MediaPipe model~\cite{lugaresi2019mediapipe,kumar2019face} detects frontal faces, so it misses non-frontal, occluded, or low-resolution faces~\cite{thaher2025comprehensive}. 
The Ultralytics YOLO-pose models~\cite{ultralytics_yolo11,maji2022yolo,jocher2026yolo26} approach, evaluated in the v11 and v26
versions, predicts a bounding box and 17 keypoints per person, followed by a mask anchored to the shoulders. 
The \texttt{YOLOv11m} model detects each person and masks the top half of their bounding box. 
A \texttt{YOLOv7-tiny} model~\cite{wang2023yolov7,pinto2022yolov7head} fine-tuned for heads detects the head directly, so no additional processing is necessary in this approach.

By default, the tool uses the \texttt{YOLOv7-tiny} model to detect heads. 
It targets the head directly and runs as an ONNX model through \texttt{onnxruntime}, without a heavier framework such as PyTorch, making it the lightest to deploy and the fastest to run. 
The pose and person models are also available and can be selected at runtime.

\begin{figure}[!htpb]
  \centering
  \includegraphics[width=0.8\textwidth]{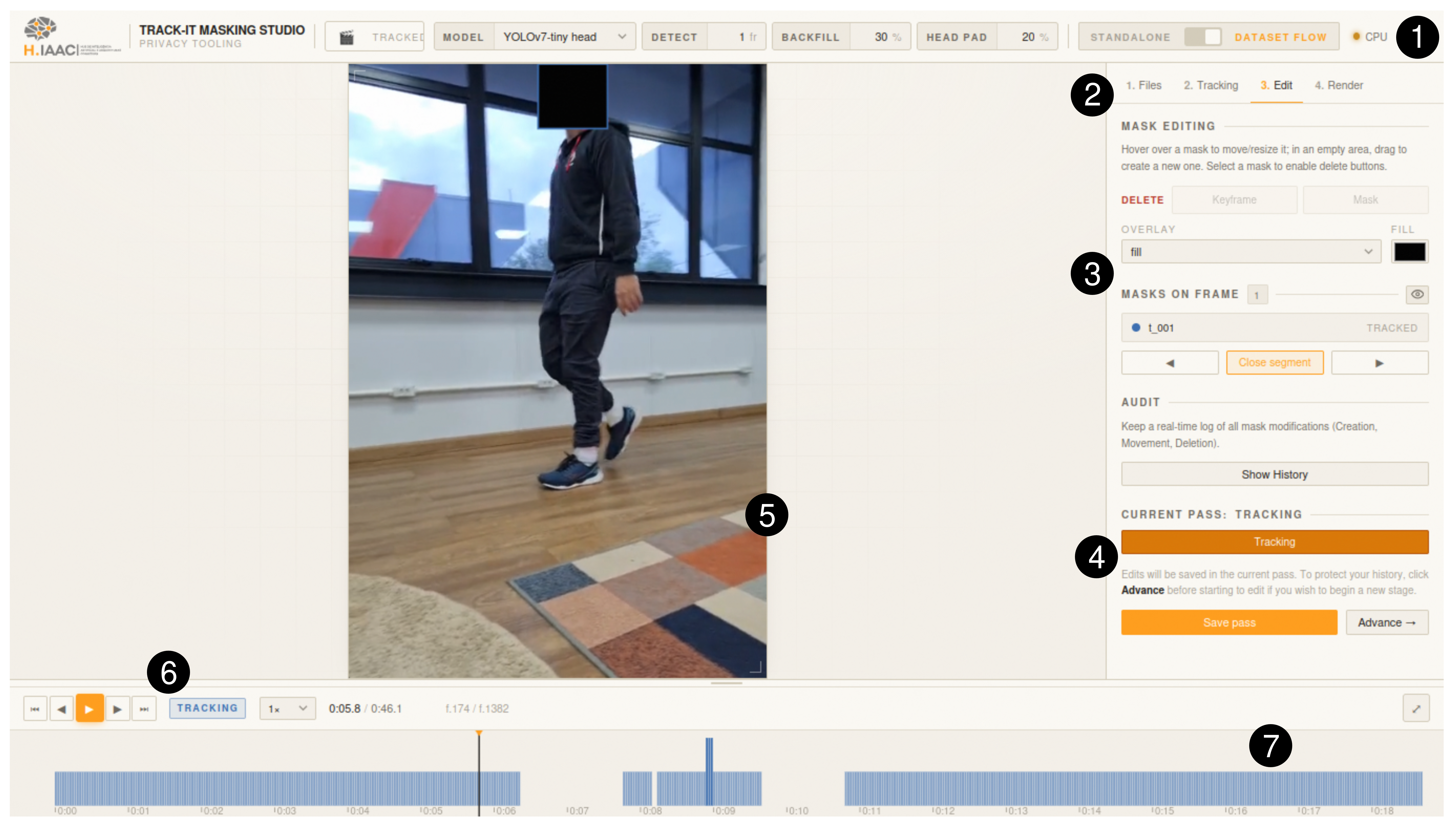}
  \caption{
    \toolkitnameshort-Masking-Studio during a manual editing pass. The heads found by tracking are masked with a solid fill, and each mask keeps a track ID so it can be followed, corrected, or ended across frames:
    \protect\blackcircle{1} Top bar with the loaded video and tracking options,
    \protect\blackcircle{2} Processing steps: Files, Tracking, Edit, and Render, 
    \protect\blackcircle{3} Mask editing tools, to delete a keyframe, a segment or a whole mask and to choose the overlay type (box, fill, blur or pixel) and color, followed by the list of masks on the current frame, with keyframe navigation and the Close segment action, 
    \protect\blackcircle{4} Current pass, with Save pass and Advance to start a new editing stage,
    \protect\blackcircle{5} Video frame; masks can be moved, resized or drawn directly on the frame,
    \protect\blackcircle{6} Playback controls, with frame-by-frame navigation, playback speed and time/frame counter,
    \protect\blackcircle{7} Timeline with the number of people detected along the video.
    }
    \label{fig:toolui}
\end{figure}

The interface is organized as a four-stage pipeline, as illustrated in Figure~\ref{fig:toolui}:
\begin{itemize}

    \item \textbf{Files}: upload a video or select one from the library.

    \item \textbf{Tracking}: detect heads in each frame and link the detections of the same head across frames into a track, a sequence of masks that share one track ID from a start frame to an end frame.
    To save runtime, frames can be skipped and the masks interpolated over the gaps.
    
    \item \textbf{Edit}: create, move, resize, or delete masks, and correct the tracks.
    The tracker may lose a track when a person is occluded or leaves the scene, and assign a new ID when the person reappears, splitting one identity into several tracks; it may also drift to another object or miss a face for a few frames.
    Three operations adjust the interval of a track to fix these cases:
    \emph{end} stops a track at the current frame, for example when it has drifted to another object;
    \emph{reactivate} resumes an ended track at a later frame under its original ID, so a person who reappears keeps a single identity;
    and \emph{extend} moves the end of a track to a later frame, adding the mask to all frames in between, which covers short gaps where the detector failed to detect the face.

    \item \textbf{Render}: apply the masks as blur, pixelation, or a solid fill and export the video.

\end{itemize}
The automatic tracking is stored as pass 0, and manual edits are saved in later passes (Manual 1, Manual 2, \ldots), each started with the Advance action, so earlier passes are preserved for reproducibility and auditing, while an edit history logs every change.
Each detected head box can be expanded by a margin before masking. 
The masks are saved for every frame, with their boxes, track IDs and state, so each pass and every later analysis use the same data. 
The backend is a REST API with a WebSocket channel for progress, so the tool can also run without the interface for batch processing.

\subsection{\toolkitnameshort-Labeler: An annotation interface}
\label{sec:jupyter_annotation}

\begin{figure}[!htpb]
    \centering
    \includegraphics[width=0.8\linewidth]{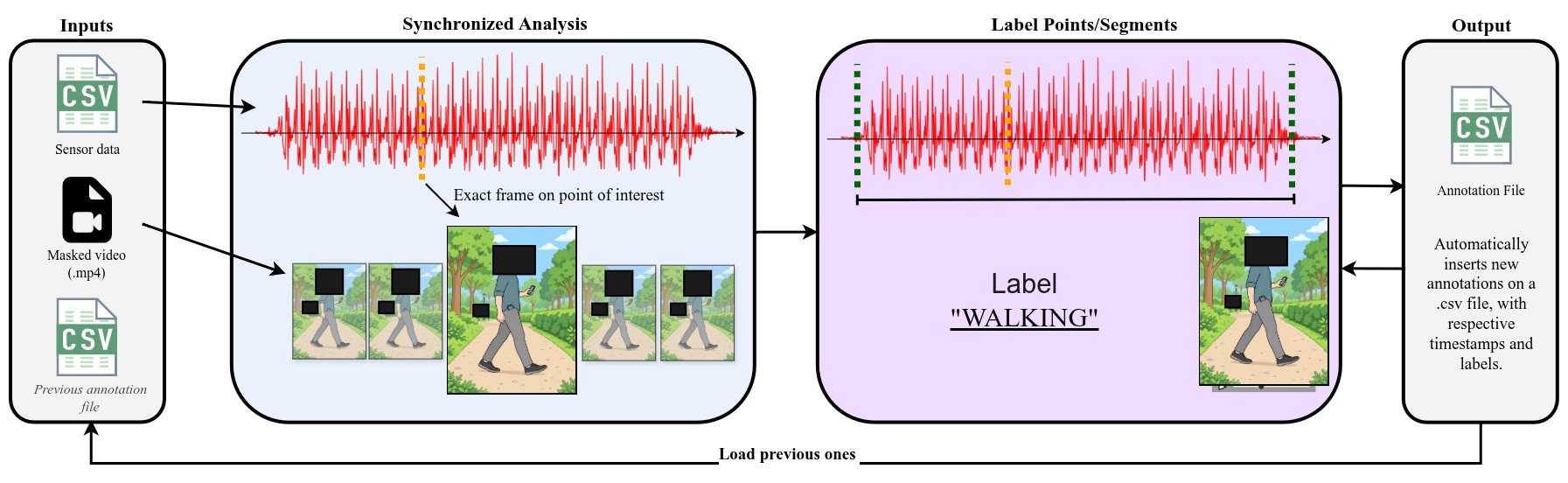}
    \caption{
        Annotation tool workflow illustrating the main features upon sensor data and video upload, including synchronized analysis, segment labeling, and automatic generation of structured annotation files.
        \label{fig:annotation-diagram}
    }
\end{figure}

Leveraging the collected sensor data and masked videos, another component of the toolkit is the data labeling tool. 
As depicted in Figure~\ref{fig:annotation-diagram}, the tool manages the complete annotation workflow of the synchronized time series data and video recordings. 
Through an interactive graphical interface, it enables the exploration, analysis, and manual labeling of the data, while relying on a reactive Dash backend that integrates data management and the interface into a single architecture.

\begin{figure}[!htpb]
    \centering
    \includegraphics[width=0.8\linewidth]{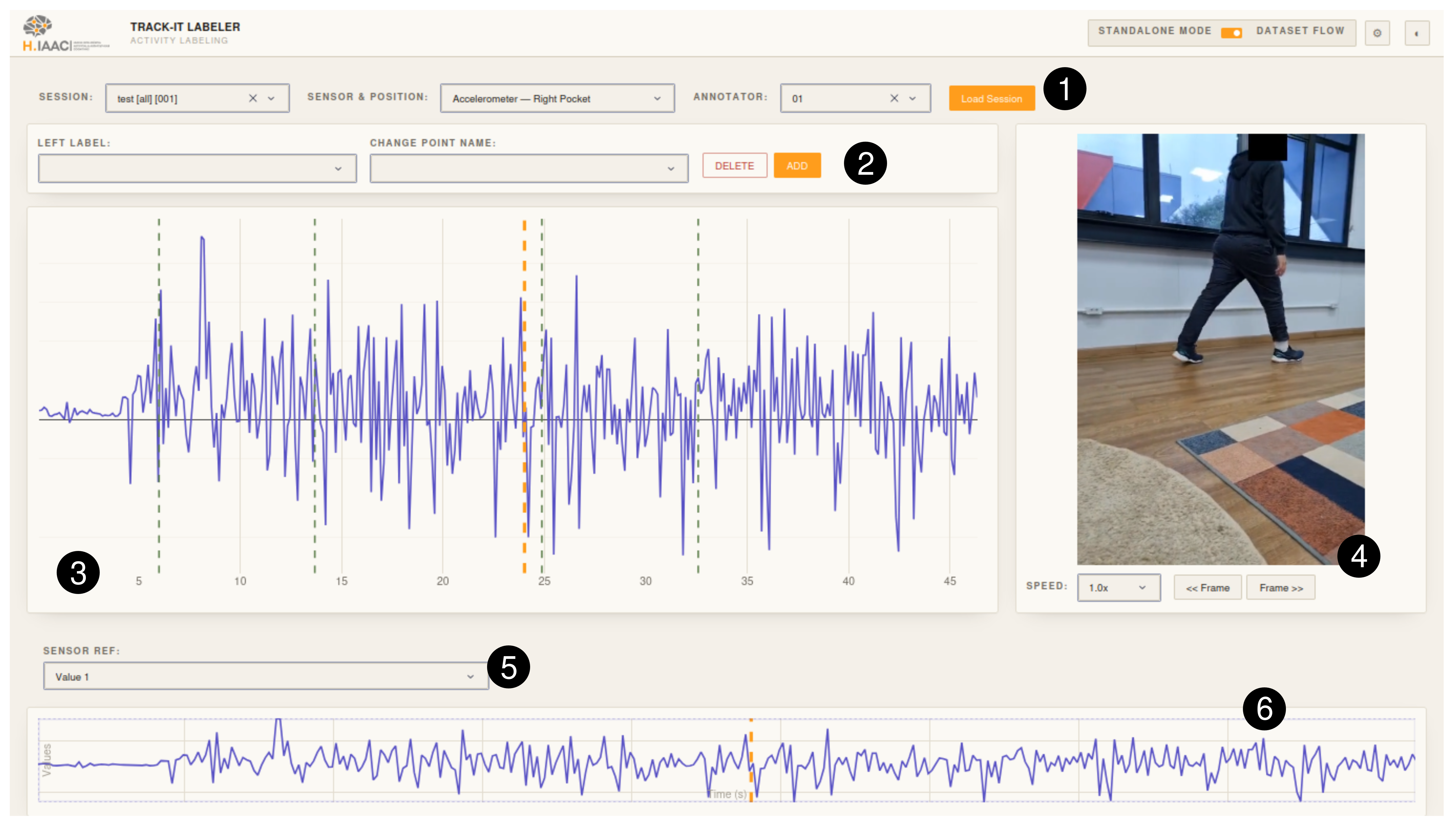}
    \caption{
        The interface of the data labeling tool:
        \protect\blackcircle{1} Session and annotator manager, to load sensors and video,
        \protect\blackcircle{2} Label configurations, with a list of labels, change point number, add or remove buttons,
        \protect\blackcircle{3} Time-series annotation chart, synced with video by the orange marker,
        \protect\blackcircle{4} Video interface, with control options,     
        \protect\blackcircle{5} Sensor signal selector to use on the charts,
        \protect\blackcircle{6} Time-series zoom selector, to focus on certain areas, displayed on \protect\blackcircle{3}.
        }
        \label{fig:jupyter_based_annotation}
\end{figure}

The interactive graphical interface, illustrated in Figure~\ref{fig:jupyter_based_annotation}, is composed of four main elements: a panoramic chart, a detailed chart, a video window, and interactive controls. 
The panoramic chart provides an overview of the complete time series, utilizing vertical markers to indicate potential change points, current points of interest, and previously annotated segments. For fine-grained inspection, this chart allows researchers to zoom into specific regions, highlighting on the detailed one localized activity peaks. Synchronized visual analysis is facilitated by the video window, which dynamically displays the frame corresponding to the selected instant in the time series. Finally, a suite of interactive controls supports the complete annotation workflow, enabling users to configure devices, select variables and reference sensors, navigate the timeline, and seamlessly add, modify, or remove activity labels.

 During data loading, the interface seamlessly accesses the standardized repositories of CSV and MP4 files generated by the server's processing tools presented at Section~\ref{sec:server-infrastructure}. 
 Once the sensor data and video are selected, the tool displays the synchronized streams at millisecond resolution. 
 This allows any point in the time-series, marked by the orange dashed line in Figure~\ref{fig:jupyter_based_annotation}, to be directly correlated with the corresponding video frame. 
 Such precise synchronization is essential for visual validation of activities, especially during transitions or overlapping movements, where purely numerical interpretation could be error-prone.

 To formalize the labeling procedure, researchers can load an existing annotation file to resume prior work or initialize a new session. 
 During analysis, points of interest are identified by navigating the synchronized time series and video, and through the graphical interface, these temporal segments are demarcated with appropriate semantic labels. 
 In our example, these labels specify the type of human activity being performed on that segment, such as static postures (\eg, sitting) or dynamic movements (\eg, walking). 
 Ultimately, the completed annotations per annotator are exported as a structured CSV file that records the exact timestamps of each annotated change point alongside its corresponding label. 
 The exported annotations represent activity change points, with columns \texttt{timestamp, left\_label, change\_point\_name, change\_point\_time, sensor\_ref}; each change point marks the end of the activity with that name, and timestamps are expressed in seconds relative to the beginning of the video. 
 This change-point based format is compact and compatible with machine learning tasks that require temporal labeled segments.

\subsection{\toolkitnameshort-Viewer: A visualization interface}
\label{sec:data-vizualization-tool}

\begin{figure}[!htpb]
    \centering
    \includegraphics[width=0.8\linewidth]{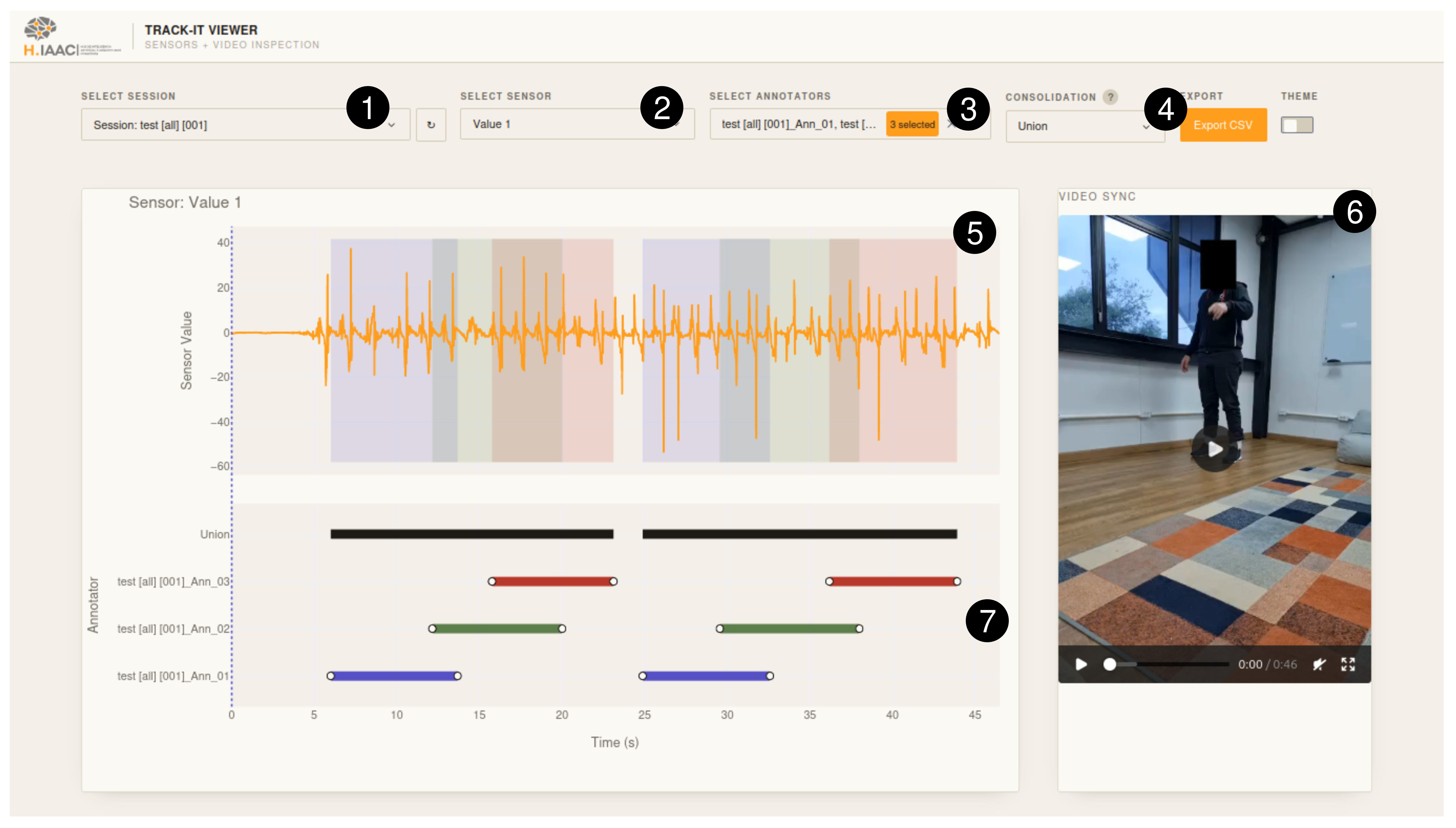}
    \caption{
        \toolkitnameshort-Viewer interface, showing the selected sensor signal with the
        labeled activities, by 3 annotators:
        \protect\blackcircle{1} Session selector,
        \protect\blackcircle{2} Sensor signal selector,
        \protect\blackcircle{3} Annotators selector,
        \protect\blackcircle{4} Option to consolidate,
        \protect\blackcircle{5} Chart toolbar (zoom, pan and export),
        \protect\blackcircle{6} Synchronized video,
        \protect\blackcircle{7} Labeled activities of each annotator as colored
        segments, along with the consolidation. 
        A draggable time marker shows the sensors synchronized with the video.
        \label{fig:viewer}
    }
\end{figure}

The last component, \toolkitnameshort-Viewer, is a configurable web-based interface for synchronized exploration of the processed sessions, as shown in Figure~\ref{fig:viewer}. 
After specifying the paths to the sensor data, videos, and annotations folders, users can independently inspect each session data through its sensor signals, activity labels, and corresponding video. 
The selected signal is displayed over time with the labeled activity intervals overlaid as colored segments alongside the video. 
A draggable time marker links both views: video playback advances the marker along the signal, while selecting a point on the signal seeks the video to the corresponding instant. 
This bidirectional navigation enables frame-level inspection of the annotations and facilitates both dataset quality control and multi-annotator review.

The interface also supports the comparison and consolidation of annotations from multiple labelers. 
Users can inspect the annotations jointly and compute their union or intersection, with the resulting labels exported as a new annotation CSV file. 
This functionality makes disagreements between annotators explicit and supports collaborative review and reproducible annotation consolidation, reducing annotation bias.

 \section{Validation}
\label{sec:validation}

This section presents the validation of the toolkit, with the goal of demonstrating the effectiveness in collecting and pre-processing multimodal data from multiple devices and domains in real experiment sessions. 
We first evaluated the face masking application with a qualitative comparison on a public video and a quantitative evaluation on 25 annotated videos. We then evaluated inter-device temporal
synchronization and used the synchronized
video to identify and annotate the movement
intervals in the sensor recordings.

\subsection{Face Anonymization}

We evaluated the face anonymization tool along two complementary dimensions: masking coverage and runtime. 
A manually validated annotation was used as the reference throughout this section. 
Four quantities were adopted to evaluate the masking, as summarized in Table~\ref{tab:masking_metrics}.

\begin{table}[H]
    \centering
    \small
    \caption{
        Metrics adopted for the masking validation.
        \label{tab:masking_metrics}
    }
    \begin{tabular}{@{}lll@{}}
        \toprule
        {\bf Metric} & {\bf Definition} & {\bf Unit} \\
        \midrule
        Total Masks & Total number of masks generated over all videos. & count \\[2pt]
        Masking Coverage & $\sum_i m_i / \sum_i g_i$, where $m_i$ is the number of generated masks and $g_i$ is the & \% \\
                         & number of reference masks for video $i$. &  \\[2pt]
            Missing Boxes & Sum of the positive differences between the reference and generated boxes counts for each video,& count\\ &denoted by$\sum_i \max(0, g_i-m_i)$.&  \\[2pt]
        FPS & Average processing throughput measured in frames per second. & fps \\
        \bottomrule
    \end{tabular}
\end{table}

Table~\ref{tab:modelcmp} compares the evaluated models in terms of masking coverage, total masks produced, and processing speed (FPS) on a demonstrative video\footnote{\url{https://github.com/pawelzeja098/Pose-Estimation-Testing-YOLO-mmpose}}. 
The \texttt{YOLOv7-tiny} head model recovered the largest part of faces among the automatic detectors, \texttt{MediaPipe} the fewest, and the pose models were slower but allowed a more conservative upper-body masking.

\begin{table}[ht]
    \centering
    \small
    \caption{
        Automatic face anonymization comparison of different models on a demonstrative video.
        \label{tab:modelcmp}
    }
    \begin{tabular}{@{}llll@{}}
        \toprule
        \textbf{Model} & \textbf{Coverage} & \textbf{Total masks} & \textbf{FPS} \\
        \midrule
        Label (manual)    & 100\,\%  & 1859 & --    \\
        \texttt{YOLOv7-tiny-head}  & 85.6\,\% & 1592 & 12.7  \\
        \texttt{YOLOv11m}          & 78.1\,\% & 1452 & 3.9   \\
        \texttt{YOLOv26m-pose}     & 67.3\,\% & 1251 & 2.0   \\
        \texttt{YOLOv11x-pose}     & 62.1\,\% & 1155 & 0.7   \\
        \texttt{MediaPipe}         & 11.6\,\% &  215 & 156.4 \\
        \bottomrule
    \end{tabular}
\end{table}

\begin{figure}[ht]
  \centering
  \begin{subfigure}[t]{0.32\textwidth}
    \includegraphics[width=\linewidth]{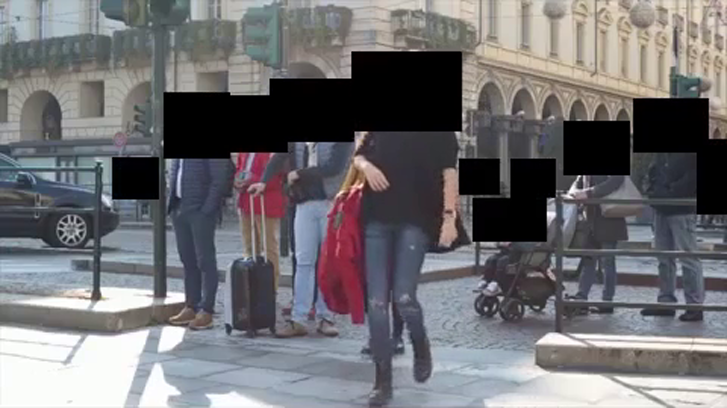}
    \caption{Label (manual)}
  \end{subfigure}\hfill
  \begin{subfigure}[t]{0.32\textwidth}
    \includegraphics[width=\linewidth]{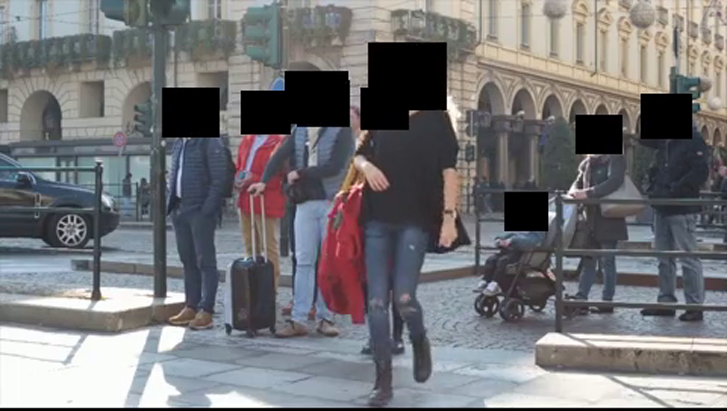}
    \caption{\texttt{YOLOv7-tiny-head}}
  \end{subfigure}\hfill
  \begin{subfigure}[t]{0.32\textwidth}
    \includegraphics[width=\linewidth]{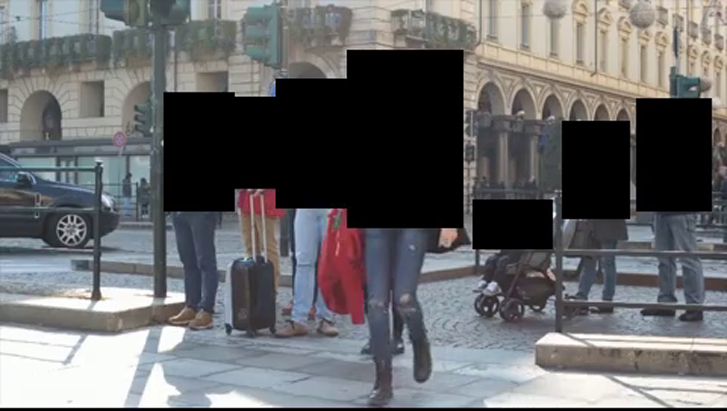}
    \caption{\texttt{YOLOv11m}}
  \end{subfigure}

  \vspace{6pt}

  \begin{subfigure}[t]{0.32\textwidth}
    \includegraphics[width=\linewidth]{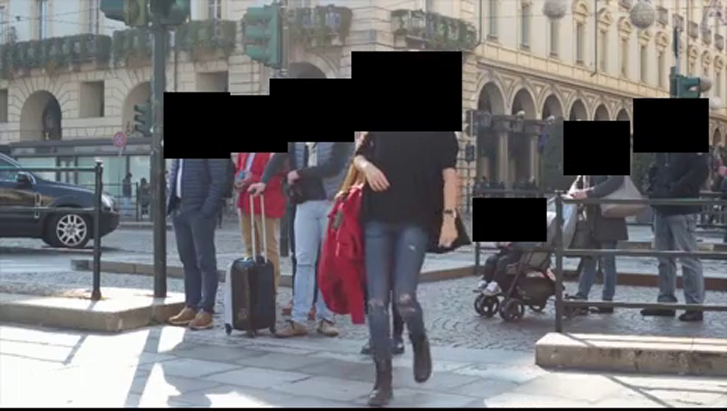}
    \caption{\texttt{YOLOv26m-pose}}
  \end{subfigure}\hfill
  \begin{subfigure}[t]{0.32\textwidth}
    \includegraphics[width=\linewidth]{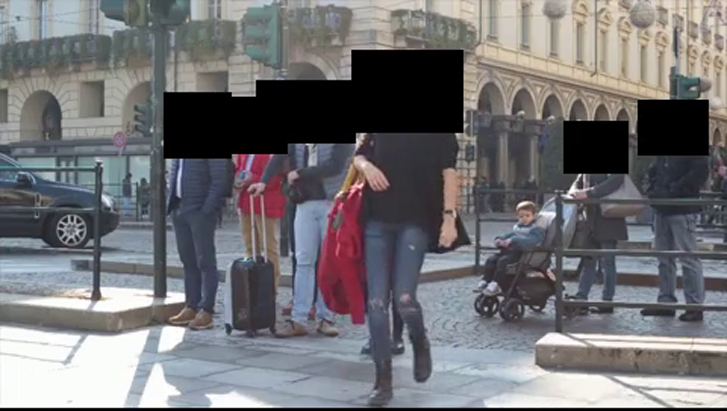}
    \caption{\texttt{YOLOv11x-pose}}
  \end{subfigure}\hfill
  \begin{subfigure}[t]{0.32\textwidth}
    \includegraphics[width=\linewidth]{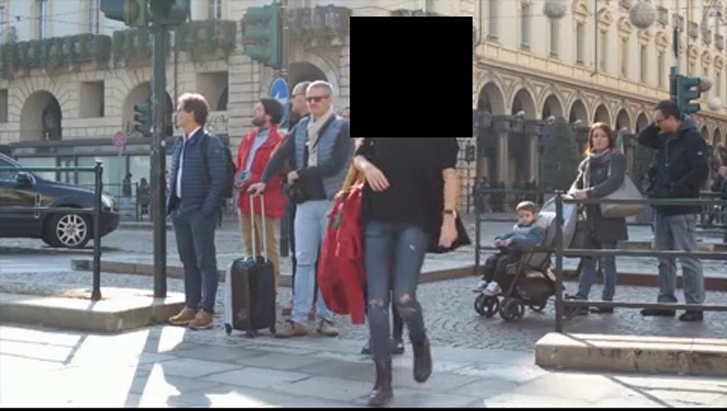}
    \caption{\texttt{MediaPipe}}
  \end{subfigure}

  \caption{
    Qualitative comparison of different masking approaches on a frame of a public test video, sorted from highest to lowest performance.
    \label{fig:framecomp}
  }
\end{figure}

\texttt{YOLOv7-tiny-head} anonymizes faces with tight head masks, closely matching the manual label, while \texttt{YOLOv11m} relies on coarser upper-body boxes. 
Coverage then drops through the pose models, which start to leave some faces visible, down to \texttt{MediaPipe}, which masks only the frontal face at the center and leaves the surrounding people visible. 
Figure~\ref{fig:framecomp} illustrates the coverage of each method on the same frame, ordered from highest to lowest performance. 

To evaluate the effectiveness of the proposed annotation pipeline, we used 25
videos recorded with the toolkit during a human activity recognition (HAR) data collection experiment with multiple activities and different users and processed them through four successive stages: 
(\textit{i}) an automatic masking pass using the selected \texttt{YOLOv7-tiny-head} model; 
(\textit{ii}) correction by Annotator~1; 
(\textit{iii}) correction by Annotator~2; and 
(\textit{iv}) a final validation stage. 
The final validated annotations are treated as the reference, and the masking coverage of every previous stage is computed using the definition presented in Table~\ref{tab:masking_metrics}.

The input video is recorded at a nominal rate of 30\,fps. Measured with \texttt{ffprobe} on the validation recordings, the effective frame rate is $30.0$\,fps and stays essentially constant, with a frame-interval standard deviation below $0.22$\,ms and no interval above $50$\,ms. \toolkitnameshort-Masking-Studio addresses each frame by its position in this regular grid, so the generated masks keep their temporal alignment with the sensor timeline across the whole recording.

For each stage, masking coverage was
calculated from the total number of generated
boxes across the 25 videos and the 1,080,530
boxes in the final validated reference.
Missing boxes were calculated separately for
each video and then summed, so that additional
boxes in one recording do not compensate
for missing boxes in another.
As shown in Table~\ref{tab:stages}, the automatic stage already achieves 94.59\% masking coverage, leaving 61,691 missing boxes. The two auditing stages progressively recover the remaining masks, reducing this number to 4,723 before the final validation reaches the complete reference. These results show that the automatic detector
performs most of the masking work, while
successive manual reviews progressively reduce
the number of missing boxes.

\begin{table}[ht]
    \centering
    \small
    \caption{
        Masking results across the four pipeline stages, an automatic tracking pass followed by two annotator correction passes and a final validation stage, evaluated on 25 videos that together contain $1.1$M masks.
        \label{tab:stages}
    }
        \begin{tabular}{@{}lll@{}}
        \toprule
        \textbf{Stage} & \textbf{Coverage (\%)} & \textbf{Missing Boxes} \\
        \midrule
        Automatic (\texttt{YOLOv7-tiny}) & $94.59$  & 61\,691 \\
        + Annotator 1                    & $98.53$  & 18\,161 \\
        + Annotator 2                    & $99.73$  &  4\,723 \\
        Final (validated)                & $100.00$ &       0 \\
        \bottomrule
    \end{tabular}
\end{table}

\subsection{Synchronization}

As discussed in Section ~\ref{ssec:sync-challenges}, synchronization is the central challenge of multi-device collection, arising both within each smartphone and across smartphones. To evaluate how well \toolkitname handles both levels, an experiment was conducted with five smartphones stacked and taped together, so that any residual lag between their signals reflects the acquisition and synchronization pipeline as a whole. 
Accordingly, the following names were used throughout the synchronization experiments: \emph{Annotator}, \emph{Right Pocket}, \emph{Left Pocket}, \emph{Right Hand}, and \emph{Crossbody Bag}.

The devices were therefore subjected to the same set of movements, so that the lag observed between the signals measures the residual temporal misalignment of the acquisition and synchronization pipeline.
The stack was subjected to a sequence of movements performed on a table, namely horizontal displacement, horizontal displacement with a change in stack orientation, vertical lifting and dragging across the table, while a video was recorded simultaneously with an additional smartphone dedicated for recording.

Two runs were performed at sampling rates $(f_s)$ of 10\,Hz and 100\,Hz, collecting data from the accelerometer, linear accelerometer, and gyroscope sensors. 
Of the three recorded inertial streams, we report synchronization metrics for two complementary cases: the gyroscope, a physical IMU sensor, and the linear accelerometer, a virtual stream that the Android framework derives from the accelerometer by removing the gravity component. 
Validating one physical and one fused stream shows that the synchronization holds regardless of whether a signal is a direct hardware reading or a derived one.

The 10\,Hz run lasted approximately $799.2$~s ($\approx 13$~min) and the 100\,Hz run approximately $1036.4$~s ($\approx 17$~min), as measured from the exported sample timestamps. It should be noted that $f_s$ defines the polling rate of the application rather than the rate at which the sensor produces events. 
Every $1/f_s$ seconds, the most recent sensor reading is retrieved and held (sample-and-hold), and intermediate events are discarded. 
As a consequence, the delay between a physical event and the sample that captures it can reach one sampling period (100\,ms at 10\,Hz and 10\,ms at 100\,Hz). Since each device polls with its own phase, this mechanism may introduce additional uncertainty in the inter-device lag estimates, independently of clock-offset estimation, and is more pronounced at 10 Hz.

\begin{figure}[H]
    \centering
    \includegraphics[width=0.9\linewidth]{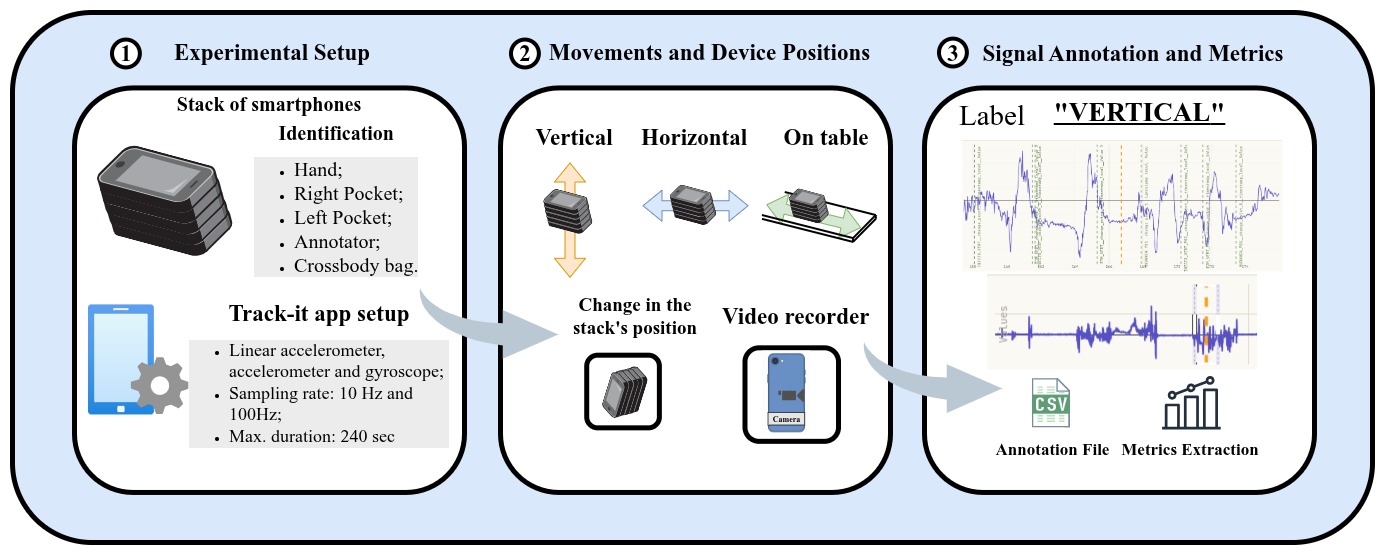}
    \caption{
        Experimental setup and synchronization protocol: 
        \protect\blackcircle{1} five-device stack configuration, 
        \protect\blackcircle{2} sequence of controlled displacement movements, and 
        \protect\blackcircle{3} signal-video alignment for change-point annotation yielding activity windows and metrics extraction.
        \label{fig:sync_diagram}
    }
\end{figure}

\begin{figure}[H]
    \centering
    \includegraphics[width=0.8\linewidth]{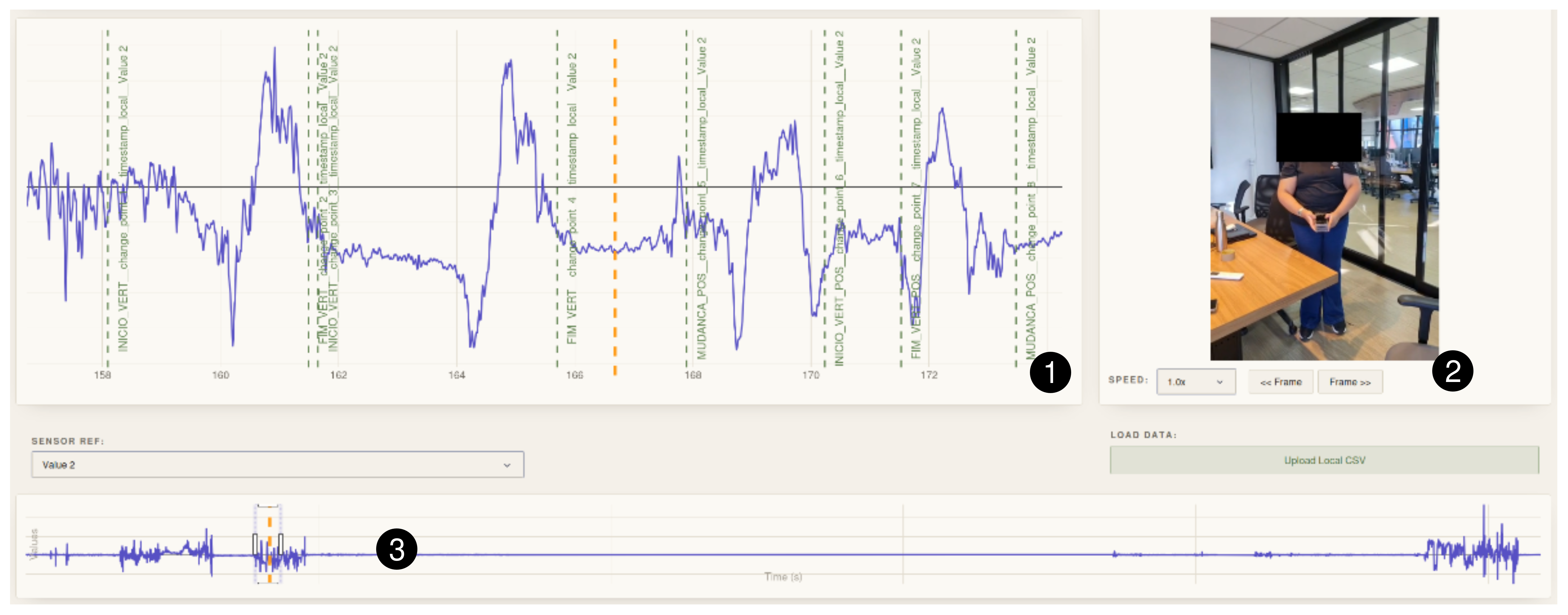}
    \caption{
        Annotation interface of the toolkit used during the inter-device
        synchronization experiment:
        \protect\blackcircle{1} Sensor signal with vertical dashed lines marking the
        manually labeled change points,
        \protect\blackcircle{2} Video synchronized with the selected instant (orange
        marker),
        \protect\blackcircle{3} Time-series zoom selector, highlighting the specific
        interval shown in \protect\blackcircle{1}.
        \label{fig:sync_annotation}
    }
\end{figure}

Figure~\ref{fig:sync_diagram} shows the experimental protocol. 
The start and end instants of each movement were annotated from the video using the annotation tool (Figure~\ref{fig:sync_annotation}), which displays the sensor signal aligned with the synchronized video and lets the operator mark, on the timeline, the change points that delimit each activity. 
This procedure yielded seven activity windows at 10\,Hz and eight at 100\,Hz.

\begin{figure}[H]
    \centering
    \includegraphics[width=0.7\linewidth]{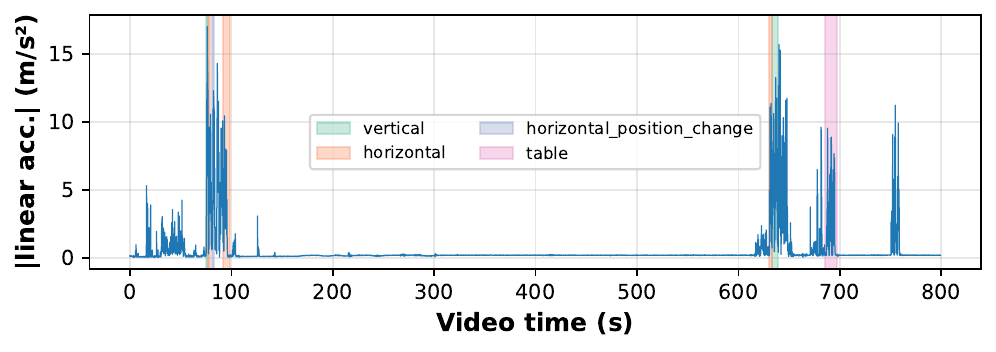}
    \caption{
        Overview of the synchronization experiments, showing the magnitude of the linear acceleration recorded by the smartphone placed in the \emph{Right Pocket}. 
        The colored bands mark manually annotated device-placement events used as reference points for the synchronization analysis: vertical movement, horizontal movement, horizontal movement with position change and horizontal movement on table.
        \label{fig:visao_geral}
    }
\end{figure}

Figure~\ref{fig:visao_geral} shows the linear acceleration magnitude of the \emph{Right Pocket} device over the entire recording, with the annotated windows highlighted. 
The signal is concentrated in two activity blocks separated by $\approx 8$~min of rest, during which the magnitude remains close to zero, consistent with the controlled protocol of two activity sequences separated by a rest interval.
Within the annotated windows, 15 acceleration peaks and 11 rotation peaks were detected, used as candidate instants to cross-check the video annotations and to delimit the segments submitted to cross-correlation.

After the sessions data were collected, four quantities were adopted for the extraction of the results, which are described in Table~\ref{tab:sync_metrics}.

\begin{table}[H]
    \centering
    \small
    \caption{
        Metrics adopted in the synchronization validation.
        \label{tab:sync_metrics}
    }

    \renewcommand{\arraystretch}{1.12}
    \setlength{\tabcolsep}{5pt}

    \begin{tabularx}{\linewidth}{
        @{}
        >{\raggedright\arraybackslash}p{0.23\linewidth}
        >{\raggedright\arraybackslash}X
        >{\centering\arraybackslash}p{0.07\linewidth}
        @{}
    }
        \toprule
        \textbf{Metric} &
        \textbf{Definition} &
        \textbf{Unit} \\
        \midrule

        Lag &
        Temporal shift maximizing the cross-correlation
        between signal magnitudes for each device pair
        and annotated window. Signals are resampled at
        $10f_s$ (10\,ms resolution at 10\,Hz;
        1\,ms at 100\,Hz). &
        ms \\
        \addlinespace[5pt]

        Synchronization jitter &
        Standard deviation of the estimated lag across
        the annotated windows,
        quantifying window-to-window variability
        in inter-device lag. &
        ms \\
        \addlinespace[5pt]

        Sampling jitter &
        Variation in the interval ($\Delta t$) between
        consecutive exported timestamps, relative to
        the nominal $\Delta t = 1/f_s$
        (100\,ms at 10\,Hz; 10\,ms at 100\,Hz).
        A tolerance of $\pm20\%$ is considered
        ($\pm20$\,ms and $\pm2$\,ms, respectively).
        This measures the regularity of the exported
        timestamp grid. &
        ms \\
        \addlinespace[5pt]

        Pearson correlation ($r$) &
        Agreement between waveforms at zero lag,
        used as an auxiliary quality measure. &
        -- \\

        \bottomrule
    \end{tabularx}
\end{table}

As stacked smartphones form a rigid body subjected to identical motion, any device is equally valid as a temporal reference. 
\emph{Right Pocket} was therefore adopted arbitrarily, and the analyses were replicated for the linear accelerometer and for the gyroscope. 
The dependence on this arbitrary choice is later removed by extending the analysis to all device pairs. 

Table~\ref{tab:gyr_acc_sync} summarizes the inter-device lag relative to the \emph{Right Pocket} reference. Here, lag denotes the time shift that best aligns a device's signal with that of the reference, that is, the offset with which the same physical movement appears on the shared timeline of two devices. A negative value indicates that the device records the event later than the reference, and a positive value indicates that it records it earlier. Since all devices write their samples on a common server-derived time base, a lag close to zero means that samples carrying the same timestamp on different devices correspond to the same physical instant.

At 10\,Hz, nearly all estimated lags were zero, while the few non-zero values correspond to a single $10$\,ms step of the resampling grid. Since the underlying signals are sampled every 100\,ms, these values are well below the sampling period and should be interpreted as bounded by the acquisition resolution rather than as synchronization errors.

At 100\,Hz, the finer 1\,ms temporal resolution reveals residual acquisition offsets that are not observable at 10\,Hz. These offsets remain below one sampling period and may reflect differences in sensor acquisition and timestamp alignment.
Relative to the reference device, the linear accelerometer exhibited mean lags ranging from $-3.75$ to $0$\,ms, with synchronization jitter at or below $2.5$\,ms, while the largest absolute mean lag for the gyroscope was $1.50$\,ms. 
Overall, the observed offsets remain on the order of only a few milliseconds.

\begin{table}[H]
    \centering
    \small
    \caption{
        Inter-device lag relative to an arbitrary reference device, aggregated over the annotated windows, for the linear accelerometer and the gyroscope at both sampling rates ($f_s$). 
        Max $|$lag$|$ is the largest single-window deviation in absolute value. All lag values are given in ms.
        \label{tab:gyr_acc_sync}
    }
    \begin{tabular}{@{}ll lll lll@{}}
        \toprule
        & & \multicolumn{3}{l}{\bf Linear accel.} & \multicolumn{3}{l}{\bf Gyroscope} \\
        \cmidrule(lr){3-5}\cmidrule(lr){6-8}
        {\bf Device} & {\bf $f_s$ (Hz)} & {\bf Mean lag} & {\bf Jitter (std)} & {\bf Max $|$lag$|$} & {\bf Mean lag} & {\bf Jitter (std)} & {\bf Max $|$lag$|$} \\
        \midrule
        Annotator     &    & \phantom{$-$}0.00 & 0.00 & \phantom{0}0.00 & \phantom{$-$}1.43 & 3.78 & 10.00 \\
        Right Pocket  &    & \phantom{$-$}0.00 & 0.00 & \phantom{0}0.00 & \phantom{$-$}0.00 & 0.00 & \phantom{0}0.00  \\
        Left Pocket   & 10 & \phantom{$-$}0.00 & 0.00 & \phantom{0}0.00 & \phantom{$-$}0.00 & 0.00 & \phantom{0}0.00  \\
        Right Hand    &    & \phantom{$-$}0.00 & 0.00 & \phantom{0}0.00 & $-$1.43 & 3.78 & 10.00 \\
        Crossbody bag &    & \phantom{$-$}1.43 & 3.78 & 10.00 & \phantom{$-$}0.00 & 0.00 & \phantom{0}0.00  \\
        \cmidrule(lr){1-8}
        Annotator    &     & $-$3.00 & 2.33 & \phantom{0}7.00 & $-$0.25 & 0.46 & \phantom{0}1.00  \\
        Right Pocket &     & \phantom{$-$}0.00 & 0.00 & \phantom{0}0.00 & \phantom{$-$}0.00 & 0.00 & \phantom{0}0.00  \\
        Left Pocket  & 100 & $-$3.75 & 2.43 & \phantom{0}6.00 & $-$1.50 & 1.20 & \phantom{0}3.00  \\
        Right Hand   &     & $-$0.38 & 1.30 & \phantom{0}2.00 & $-$0.75 & 0.89 & \phantom{0}2.00  \\
        Crossbody bag&     & $-$1.38 & 2.50 & \phantom{0}6.00 & $-$0.38 & 0.52 & \phantom{0}1.00  \\
        \bottomrule
    \end{tabular}
\end{table}

\begin{figure}[H]
    \centering
    \subfloat[Linear acceleration, $f_s = 10$\,Hz.]{%
        \includegraphics[width=0.49\linewidth]{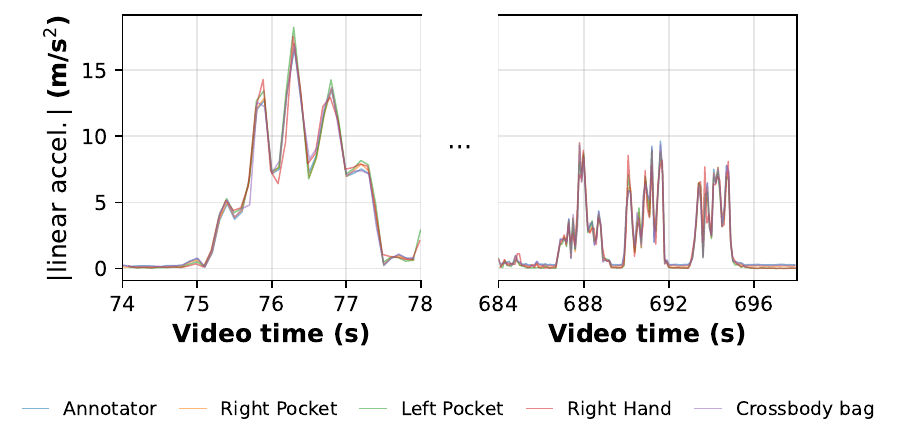}%
        \label{fig:overlay_sensors_acc}}
    \hfill
    \subfloat[Angular velocity, $f_s = 10$\,Hz.]{%
        \includegraphics[width=0.49\linewidth]{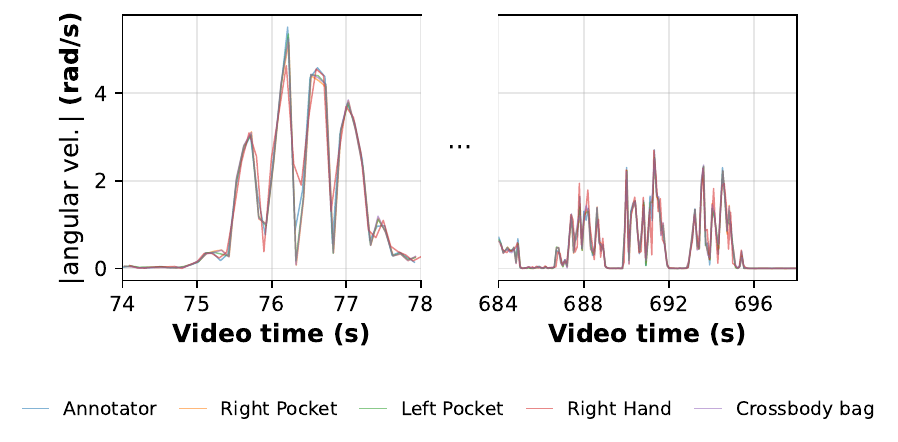}%
        \label{fig:overlay_sensors_gyro}}

    \vspace{0.6em}

    \subfloat[Linear acceleration, $f_s = 100$\,Hz.]{%
        \includegraphics[width=0.49\linewidth]{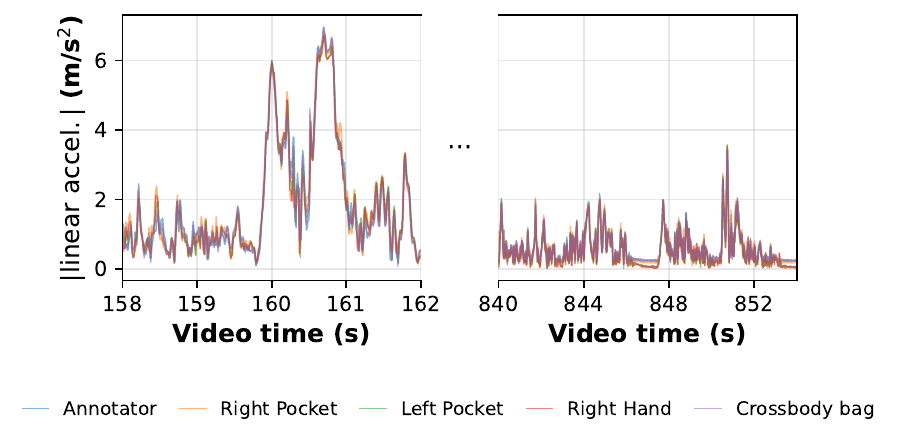}%
        \label{fig:overlay_sensors_acc_100}}
    \hfill
    \subfloat[Angular velocity, $f_s = 100$\,Hz.]{%
        \includegraphics[width=0.49\linewidth]{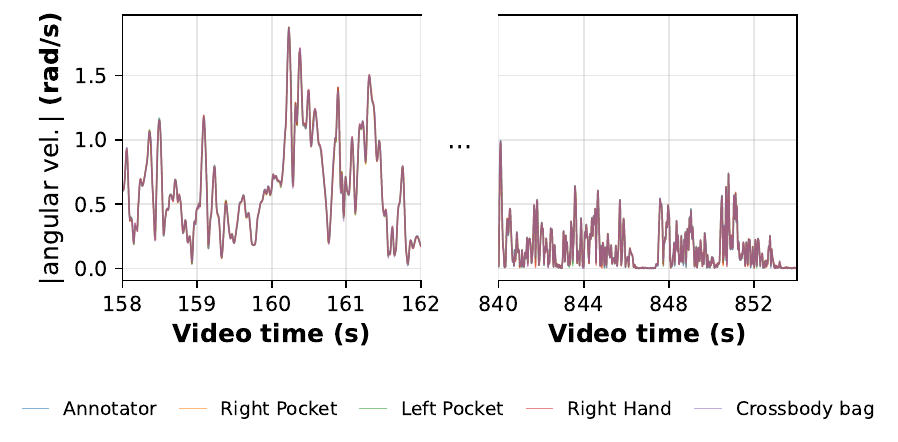}
        \label{fig:overlay_sensors_gyro_100}}
    \caption{
        Device overlay in the ``vertical movement'' and ``horizontal movement on table'' windows as a function of time since the start of the video, for the linear accelerometer (left) and the gyroscope (right), at $f_s = 10$\,Hz (top) and $100$\,Hz (bottom). 
        The five devices are nearly indistinguishable in every panel.
        \label{fig:overlay_all}
    }
\end{figure}

Figure~\ref{fig:overlay_all} overlays the five devices for both sensors at both sampling rates, in two windows taken at the extremes of recording: the ``vertical'' movement near the start and the ``on table'' movement near the end. 
In every panel the curves are visually indistinguishable: the oscillations almost coincide with no perceptible horizontal shift, which corroborates the near-zero lags. 
Since this agreement holds equally at the beginning and at the end of the collection, it provides visual evidence that no relative drift was observed over the recording. 
The differences are confined to amplitude, below $10\%$ of the peak value, and are attributable to the position of each device within the stack, which also entails calibration variations between sensors.

The analysis was then extended to all device pairs, removing the dependence on the arbitrary reference device. 
This analysis confirms that the largest mean lag in absolute value was $1.4$\,ms at 10\,Hz and $3.75$\,ms at 100\,Hz (between \emph{Left Pocket} and \emph{Right Pocket}), while no accumulated lag was observed over the recording. 
These findings indicate that no substantial
accumulation of inter-device lag was
observed during the evaluated recordings.

The exported timestamps for the accelerometer and gyroscope followed a uniform temporal grid for all devices, with a constant inter-sample interval. This reflects regularization of the output stream and should be distinguished from the regularity of the physical event delivery by the operating system. The same behavior occurs at 100\,Hz: the inter-sample interval remains exactly $10.0$\,ms, with zero jitter, confirming the regularization of the timestamps.

These findings validate the single-offset synchronization strategy adopted by the mobile data collection application, in which the server-time offset is estimated once at the beginning of the recording and applied throughout the session. 
At 10\,Hz, the lag remained at or below one step of the resampling grid ($10$\,ms). The 100 Hz round refined the temporal resolution of the estimate by an order of magnitude, from 10 to 1 ms, and the largest absolute mean lag then reached only 3.75 ms, below half of the sampling period, while individual windows still spanned up to a few milliseconds. 

Across approximately 13 and 17 minutes of recording, no relative drift was observed between devices.
Together with the high waveform agreement measured by a median Pearson correlation coefficient of $r=0.997$ for the linear accelerometer and $r=0.998$ for the gyroscope, these results support the temporal consistency of \toolkitname under the evaluated experimental conditions, though this validity remains bounded by the explored session length, with substantially longer recordings potentially requiring periodic re-synchronization to compensate for clock drift that accumulates over time. 
This mirrors Ansari \etal~\cite{ansari2019wireless}, who report stable offsets over about one hour before resynchronization is needed. 
Our experimental window lies well within that margin, though it does not establish stability for multi-hour sessions.

\section{Conclusions and Future Work}
\label{sec:conclusion}

This work presented \toolkitname, an open-source toolkit for building multimodal datasets that integrates five components: 
(\textit{i}) \toolkitnameshort-App, an Android data collection application that acquires and synchronizes data from video, inertial and environmental sensors across multiple devices simultaneously; 
(\textit{ii}) \toolkitnameshort-Server, a server infrastructure and a post-processing pipeline that aligns and validates data integrity, and organizes it in a structured repository; 
(\textit{iii}) \toolkitnameshort-Masking-Studio, a local face-anonymization tool that combines automatic computer-vision detection with manual auditing; 
(\textit{iv}) \toolkitnameshort-Labeler, an annotation interface that enables labeling activities on the sensor signal synchronized with the video; and 
(\textit{v}) \toolkitnameshort-Viewer, a visualization interface designed to provide synchronized playback of sensor feeds, video, and annotation data alongside multi-annotation consolidation.

The validation of \toolkitnameshort-App and \toolkitnameshort-Masking-Studio confirmed the robustness of the toolkit. 
In temporal synchronization, the largest mean absolute lag between any two devices was 3.75\,ms, below half a sampling period, with no relative drift over approximately 13 and 17\,minutes of recording, and with a median Pearson correlation of $r=0.997$ for the linear accelerometer, and $r=0.998$ for the gyroscope. 
Regarding anonymization, the automatic detector achieved 94.59\% masking coverage relative to the validated reference, while human auditing completed the masking up to full agreement on 25 annotated videos. 
Together, these results demonstrate that \toolkitname enables the construction of temporally consistent multimodal datasets, with anonymized videos that preserve participant privacy with reduced additional manual effort.

Building on the validation and the exploration of the components, the public release of the toolkit broadens the potential for reuse, both in an integrated and in an individual way. 
The Android application simplifies running multi-device experiments by centralizing session configuration, synchronized acquisition of multiple sensors (with the server), and collection-quality monitoring, while the server infrastructure automates the validation, organization, and storage of the data for later processing. 
In parallel, the anonymization, annotation, and inspection tool can be used independently in other scenarios involving video privacy and the curation of synchronized time series based on standardized files. 
Together, the presented contributions reinforce the potential of \toolkitname as an open toolkit for the acquisition, anonymization, and curation of multimodal datasets, reducing the engineering effort required to build high-quality multimodal datasets.

Although the toolkit already offers an integrated set of reusable tools, there are still opportunities to expand its functionality. 
As a continuation of this work, the collection application could incorporate support for new sensors and devices, as well as features that make configuring, monitoring, and reproducing multi-device experiments even simpler and more scalable. 
In addition, the synchronization strategy could be evaluated in more challenging scenarios and domains beyond HAR, investigating the impact of different connectivity conditions, battery levels, on-body device distribution, and longer recordings on the robustness of the synchronization mechanism.

For \toolkitnameshort-Masking-Studio, future work includes investigating strategies that balance a higher coverage with a lower processing time in the video anonymization. 
For the annotation interface, user-assistance mechanisms could be incorporated, such as automatic suggestions of \emph{change points} from the temporal signals, reducing manual effort and speeding up the data-curation process. These directions aim to improve \toolkitname along two complementary fronts: robustness under more diverse acquisition conditions and efficiency in the subsequent processing and annotation of the collected data.

\section*{Funding}
This research was supported by the Brazilian Ministry of Science, Technology and Innovations, with resources from Law num. 8,248, of October 23, 1991, within the scope of PPI-SOFTEX, coordinated by Softex and published Arquitetura Cognitiva (Phase 3), DOU 01245.003479/2024-10. 

\section*{Conflicts of Interest}
The authors declare that they have no competing interests.

\section*{Reproducibility Statement}

The code of all the components of the toolkit is publicly available on GitHub\footnote{\url{https://github.com/H-IAAC/track-it/}}.

\bibliography{references_fixed}

\end{document}

%% file: macros.tex
\usepackage{xspace}
\usepackage[normalem]{ulem}
\usepackage{xcolor}

\def\mode{debug}

\def\modedebug{debug}
\def\modeview{view}
\def\modefinal{final}

\def\ebcolor{blue}
\def\glcolor{orange}
\def\bmcolor{olive}
\def\mmcolor{green}

\ifx\mode\modedebug

    \newcommand{\GL}[1]{{\textcolor{\glcolor}{(Gustavo: #1)}}}

    \newcommand{\GLRM}[1]{{\textcolor{lightgray}{\bf (#1)}}}

    \newcommand{\GLSUG}[1]{{\textcolor{\glcolor}{(sugest\~ao: #1)}}}

    \newcommand{\EB}[1]{{\bf \textcolor{\ebcolor}{(EB: #1)}}}

    \newcommand{\EBRM}[1]{{\textcolor{lightgray}{(#1)}}}

    \newcommand{\EBSUG}[1]{{\textcolor{\ebcolor}{(sugest\~ao: #1)}}}

    \newcommand{\BM}[1]{{\textcolor{\bmcolor}{(Beatriz: #1)}}}

    \newcommand{\BMRM}[1]{{\textcolor{lightgray}{\bf (#1)}}}

    \newcommand{\BMSUG}[1]{{\textcolor{\bmcolor}{(sugest\~ao: #1)}}}

    \newcommand{\MM}[1]{{\textcolor{\mmcolor}{(Marcos: #1)}}}

    \newcommand{\MMRM}[1]{{\textcolor{lightgray}{\bf (#1)}}}

    \newcommand{\MMSUG}[1]{{\textcolor{\mmcolor}{(sugest\~ao: #1)}}}

\else
    \ifx\mode\modeview
        \definecolor{chgcolor}{HTML}{B8860B} 
        
        \definecolor{qcolor}{HTML}{C0392B} 
        \newcommand{\showq}[1]{{\textcolor{qcolor}{[d\'uvida: #1]}}}
        \newcommand{\showtodo}[1]{{\bf\textcolor{qcolor}{[TODO: #1]}}}
    \else
        
        \newcommand{\showq}[1]{}
        \newcommand{\showtodo}[1]{}
    \fi

    \newcommand{\GL}[1]{}

    \newcommand{\GLRM}[1]{}

    \newcommand{\GLSUG}[1]{}

    \newcommand{\EB}[1]{}

    \newcommand{\EBRM}[1]{}

    \newcommand{\EBSUG}[1]{}

    \newcommand{\BM}[1]{}

    \newcommand{\BMRM}[1]{}

    \newcommand{\BMSUG}[1]{}

    \newcommand{\MM}[1]{}

    \newcommand{\MMRM}[1]{}

    \newcommand{\MMSUG}[1]{}
\fi

\ifx\mode\modefinal

\fi

\newcommand{\eg}{\emph{e.g.}\xspace}
\newcommand{\ie}{\emph{i.e.}\xspace}

\newcommand{\etal}{\emph{et al.}\xspace}